\documentclass[lettersize,journal]{IEEEtran}
\usepackage{amsmath,amsfonts}
\usepackage{algorithmic}
\usepackage{array}
\usepackage[caption=false,font=normalsize,labelfont=sf,textfont=sf]{subfig}
\usepackage{textcomp}
\usepackage{stfloats}
\usepackage{url}
\usepackage{verbatim}
\usepackage{graphicx}
\usepackage{cite}
\usepackage[hidelinks]{hyperref}
\def\BibTeX{{\rm B\kern-.05em{\sc i\kern-.025em b}\kern-.08em
    T\kern-.1667em\lower.7ex\hbox{E}\kern-.125emX}}

\usepackage{pifont}
\usepackage{booktabs}
\usepackage{multirow}
\usepackage[normalem]{ulem}
\usepackage[table]{xcolor} 
\useunder{\uline}{\ul}{}

\let\oldcite\cite
\renewcommand{\cite}[1]{\textcolor{blue}{\oldcite{#1}}}
\hypersetup{
    colorlinks=true,
    citecolor=blue,
    linkcolor=blue,
    urlcolor=blue
}

\usepackage{bm}

\newcommand{\best}[1]{$\bm{#1}$}
\newcommand{\second}[1]{\uline{$#1$}}

\begin{document}
\title{PalmGIR: Palm Crease Energy Guided Image Restoration Network for Blind Palmprint Recovery}

\author{Chengqin Wu$^\dagger$, Pinxian Zeng$^\dagger$, \textit{Graduate Student Member, IEEE}, \\ Jintao Wang, Bob Zhang*, \textit{Senior Member, IEEE}
\thanks{*: Bob Zhang is the corresponding author. 

$\dagger$: Chengqin Wu and Pinxian Zeng contribute equally to this work.

Chengqin Wu, Pinxian Zeng, Jintao Wang and Bob Zhang are with the PAMI Research Group, Department of Artificial Intelligence, University of Macau, Macau, China (e-mail: mc55216@um.edu.mo, yc57911@um.edu.mo, yc27444@um.edu.mo, bobzhang@um.edu.mo)}}


\maketitle

\begin{abstract}
Palmprints are an important biometric characteristic for identity authentication due to their high uniqueness and rich structural information. However, palmprint images can be severely degraded by noise, motion blur, low illumination, and local occlusion during acquisition. Such degradation not only reduces visual quality, but also damages identity-discriminative palm crease structures and weakens downstream recognition performance. Existing general image restoration methods mainly rely on implicit feature learning and lack explicit modeling of palm-specific structural priors.
To address this problem, we propose PalmGIR, a palm crease energy-guided identity-preserving restoration framework for blind palmprint images. The main idea is to explicitly introduce palm crease energy into the restoration process, such that image quality and identity-related structural information can be jointly preserved. Specifically, we first design a Palm Crease Neutralized Energy Module (PCNEM). It introduces an Energy Neutralization Strategy (ENS) to suppress non-target background responses while preserving prominent directional responses, providing palm crease energy priors for structural supervision. We further develop a Learnable Palm Crease Neutralized Energy Module (L-PCNEM) to extend palm crease energy modeling into deep feature spaces and enhance the perception of palm crease structures. A Global Dynamic Guidance Module (GDGM) is then introduced to model the affinity between palm crease features and pixel features, enabling efficient dynamic interaction and fusion between the two feature streams. Finally, a Residual Refinement Block (RRB) uses PCNEM-derived energy maps as explicit supervision to guide the refinement of palm crease details in the residual feature space.
Extensive experiments on multiple palmprint benchmarks and blind degradation settings demonstrate that PalmGIR achieves competitive restoration performance and effectively improves downstream palmprint recognition over degraded inputs. These results show the effectiveness of PalmGIR for identity-preserving palmprint restoration.
\end{abstract}

\begin{IEEEkeywords}
Palm crease energy, palmprint image restoration, identity-preserving restoration, palmprint recognition, dynamic guidance
\end{IEEEkeywords}

\section{Introduction}
\label{sec:intro}
\begin{figure*}[htb]
    \centering
    \includegraphics[width=0.78\textwidth]{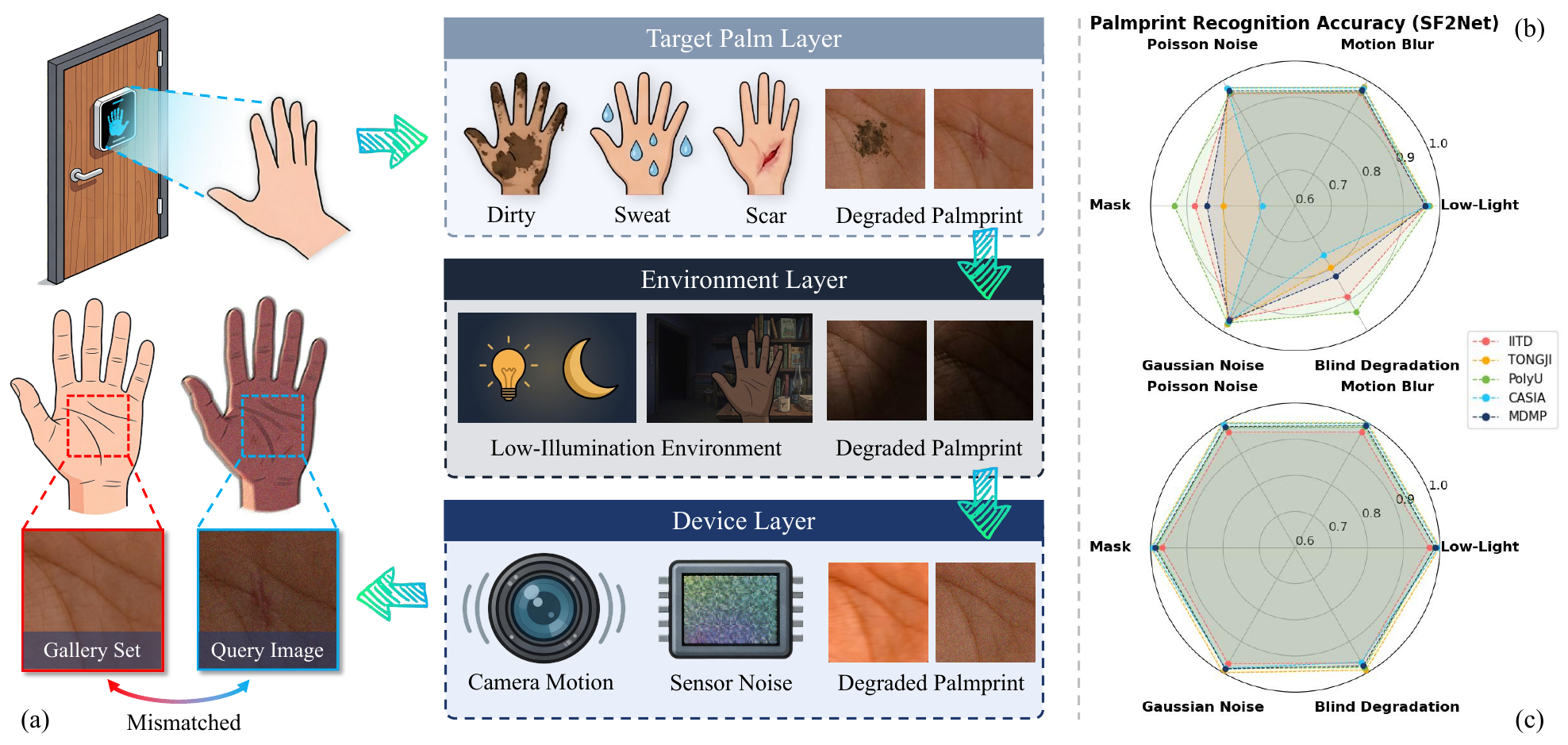} 
    \caption{(a) Cascaded degradation effects in contactless palmprint recognition. (b) Palmprint recognition accuracy in the presence of complex degradation, measured based on SF2Net. (c) Palmprint recognition accuracy of degraded images restored by PalmGIR, measured based on SF2Net.}
    \label{fig:probelm_definition} 
\end{figure*}

\IEEEPARstart{A}{s} a biometric characteristic with high uniqueness, stability, and rich textural information, palmprints have significant application value in identity authentication, forensic identification, and security systems \cite{zhang2003online, kong2009survey}. Compared with fingerprints and faces, palmprints contain abundant geometric and line features, especially palm creases, and show potential for improved resistance to forgery \cite{zhang2009online, kong2004competitive, gao2026deep}. However, under non-ideal acquisition conditions, palmprint images can be affected by complex illumination variations, sensor noise, device motion, and local occlusion \cite{matkowski2019palmprint}. These factors can cause severe blind degradation. As illustrated in Fig.~\ref{fig:probelm_definition}, Gaussian/Poisson noise, motion blur, and low-light conditions can damage important palm crease structures. This degradation not only reduces visual quality, but also weakens identity-discriminative texture information. As a result, downstream feature extraction and recognition may fail \cite{zhang2012comparative, hong2014robust}. Therefore, blind palmprint restoration should not only recover visually clear images. It should also preserve palm structures that are important for identity recognition.

In recent years, deep learning-based image restoration methods have made significant progress. Numerous Convolutional Neural Network (CNNs) \cite{zhang2017beyond, dong2015image, cui2023focal, cui2024omni} and Transformer architectures \cite{liang2021swinir, zamir2022restormer} have achieved impressive performance in general image restoration tasks. However, these methods are mainly designed for natural images. When directly applied to blind palmprint restoration, they may not sufficiently preserve identity-related palm structures. Most existing methods mainly rely on data-driven implicit feature learning. They lack explicit modeling of palm-specific structural priors. Palm creases have strong directionality and distinctive energy distribution patterns \cite{huang2008palmprint, zhang2004characterization}. These patterns are closely related to the structural characteristics of palmprints. Under severe degradation, general restoration models may fail to accurately perceive these features. Therefore, improving visual quality alone cannot fully satisfy the requirements of palmprint biometric recognition.

To address this problem, we formulate blind palmprint restoration as an identity-preserving restoration task. Based on this motivation, we propose the Palm Crease Energy Guided Image Restoration Network (PalmGIR). The main idea of PalmGIR is to explicitly introduce palm crease energy into the restoration process. Palm crease energy provides structural information about principal lines and fine wrinkles. These structures contain important identity-discriminative cues. By using this prior to guide feature learning and image reconstruction, PalmGIR aims to recover degraded palmprints while preserving information useful for downstream recognition. In this way, image restoration and biometric recognition are connected within a unified palm-specific restoration framework.

As the basis of palm crease prior modeling, we first design the Palm Crease Neutralized Energy Module (PCNEM). PCNEM is developed from existing palm crease energy extraction methods \cite{huang2008palmprint, jin2024pce}. Different from methods that mainly focus on the strength of dominant directional responses, PCNEM further considers the distinction between dominant palm crease responses and background responses. Specifically, an Energy Neutralization Strategy (ENS) is introduced to enhance the distinction between prominent directional responses and non-target background responses in the palm crease energy representation.

Based on PCNEM, we further construct three components to introduce palm crease priors into deep restoration features. First, the Learnable Palm Crease Neutralized Energy Module (L-PCNEM) extends palm crease energy modeling into deep feature spaces. It enables the network to adaptively perceive palm crease structures during restoration. Second, the Global Dynamic Guidance Module (GDGM) models the affinity between palm crease features and pixel features. It then performs dynamic feature interaction and fusion with low computational cost. Third, the Residual Refinement Block (RRB) uses PCNEM-derived energy maps as explicit structural supervision. It guides residual features to recover palm crease details more accurately. Through these components, PalmGIR introduces palm-specific structural information into different stages of restoration. The restored images therefore maintain both reconstruction quality and identity-related structural information.

The main contributions of this paper are summarized as follows:

\begin{itemize}
    \item We propose PalmGIR, a palm crease energy-guided identity-preserving restoration framework for blind palmprint images. Different from general image restoration methods, PalmGIR explicitly introduces palm-specific structural priors into the restoration process. It aims to improve image quality while preserving identity-discriminative palm crease information.
    
    \item We design PCNEM to enhance the distinction between prominent directional responses and non-target background responses in palm crease energy modeling. Based on previous palm crease energy methods, PCNEM introduces an ENS to suppress background interference in the energy representation.
    
    \item We construct L-PCNEM, GDGM, and RRB to integrate palm crease priors into deep restoration features. L-PCNEM performs learnable palm crease perception, GDGM enables dynamic interaction between palm crease and pixel features, and RRB performs palm crease energy-guided residual refinement. These components jointly strengthen structure-aware restoration.
    
    \item Extensive experiments on multiple palmprint benchmarks demonstrate the effectiveness of PalmGIR under blind degradation. PalmGIR achieves competitive restoration performance and effectively improves downstream palmprint recognition, showing its capability in identity-preserving palmprint restoration.
\end{itemize}

\section{Related Work}
\label{sec:related_work}

\subsection{Palmprint Recognition and Image Degradation}
\label{subsec:palmprint_degradation}

Palmprints contain identity‑discriminative topological features, such as principal lines and wrinkles. Early palmprint recognition methods relied on local texture and orientation encoding. For example, Zhang et al.\cite{zhang2003online} proposed a palmprint representation based on 2D Gabor phase coding with normalized Hamming distance for matching, while the Competitive Code introduced by Kong et al.\cite{kong2004competitive} extracted local dominant orientation features using a multi‑orientation filter bank. In recent years, deep network‑based methods\cite{zhao2020deep, grosz2024mobile, genovese2019palmnet} have implicitly learned high‑level semantic representations from large‑scale data, achieving impressive recognition accuracy.

However, in unconstrained acquisition environments, palmprint images are highly susceptible to severe degradations, significantly reducing feature extraction and recognition accuracy. Specifically, Carreira et al. \cite{carreira2015personal} showed that motion blur suppresses fine-grained palmprint textures, thereby weakening the robustness of high-resolution palmprint recognition. In addition, studies by Zhang et al. \cite{zhang2004characterization} and Fei et al. \cite{fei2016local} revealed that low illumination and real-world noise, such as Gaussian and Poisson noise, severely distort local contrast and gradient distributions, leading to substantial orientation errors in local-response-based algorithms and consequently degrading palmprint recognition accuracy. Overall, these blind degradations severely damage the intrinsic topological structure of palmprints, causing a sharp drop in recognition performance in unconstrained scenarios. Therefore, this paper aims to design a palmprint image restoration network for complex degradations to recover identity-discriminative palm crease information and improve the robustness of downstream recognition tasks.

\subsection{Deep Learning-based Image Restoration}
\label{subsec:dl_restoration}

In recent years, deep neural network–based image restoration has made significant progress. Early convolutional neural networks (CNNs) \cite{dong2015image, zhang2017beyond, chen2022simple, cui2023focal, cui2024omni} improved restoration performance by learning data‑driven end‑to‑end mappings. Subsequently, Transformer‑based architectures \cite{liang2021swinir, zamir2022restormer, wang2022uformer} were introduced, leveraging self‑attention to model global dependencies and achieving state-of-the-art(SOTA) performance across various restoration tasks.

Targeting palmprints as a specific biometric modality, recent studies have explored dedicated restoration methods. For instance, Zhou et al.~\cite{kaijun2024gunet} proposed GUNet, which separates high‑frequency and low‑frequency signals via wavelet transforms to restore low‑light palmprint textures. Wang et al.~\cite{wang2025palmmamba} introduced PalmMamba, combining second‑order attention state‑space models with difference convolutions to jointly capture global dependencies and local textures while preserving palmprint topology. Additionally, Wang et al.~\cite{wang2024dense} proposed the DHA network for palmprint super‑resolution, employing parallel CNN and Transformer branches to learn local and global features for high‑quality detail reconstruction.

However, existing restoration models still struggle under complex blind degradation because they do not explicitly exploit palmprint topological priors. This limits their ability to preserve critical structures and support downstream recognition. To address this, we introduce palmprint topological priors into the restoration process to improve structural recovery and recognition robustness.

\subsection{Structural Priors}
\label{subsec:priors_dynamic}

To improve the generalization of deep networks under complex degradation patterns in domain-specific tasks, explicitly introducing prior information has become an effective and widely adopted solution. In fields such as face restoration \cite{chen2018fsrnet, li2020blind}, medical image processing \cite{oktay2017anatomically, murugesan2019psi}, remote sensing image analysis \cite{wang2025semantic, qiu2023cross}, and autonomous driving visual perception \cite{sauerbeck2023camradepth, li2024semantic}, many studies have shown that explicit priors, such as edges, keypoints, anatomical contours, semantic maps, depth cues, and channel statistics, can significantly enhance structural perception and guide the recovery of more realistic and semantically consistent details. For palmprint images, palm crease structures formed by principal lines and wrinkles not only exhibit stable topology, but also carry critical identity-discriminative information \cite{huang2008palmprint, guo2009palmprint, jin2024pce}. Therefore, this work attempts to exploit palm crease information as a structural prior to explicitly guide blind palmprint restoration.

\section{Methodology}
\subsection{Palmprint Image Degradation Process}

Although contactless acquisition provides strong application potential for palmprint recognition, its performance under ideal conditions is often difficult to maintain in practical acquisition environments due to unavoidable image degradation. In particular, query images may undergo multiple cascaded degradations during acquisition. As illustrated in Fig.~\ref{fig:probelm_definition}, these degradation factors can be described from three hierarchical levels. First, local interference at the target palm layer, such as dirt, sweat, temporary scars, or local occlusion, may cause the loss of useful palmprint structures. Second, environmental factors, especially low illumination, reduce image brightness and weaken fine palm crease textures. Finally, device-related factors, including hand or camera motion and sensor noise, further introduce motion blur and mixed noise. These degradation factors may be coupled during acquisition and jointly damage identity-related palmprint structures, thereby reducing recognition reliability.

To formalize the above cascaded degradation process, let $I_{hq} \in \mathbb{R}^{H \times W \times C}$ denote a clean high-quality palmprint image. Its corresponding low-quality observation $I_{lq} \in \mathbb{R}^{H \times W \times C}$ can be modeled by the following forward degradation process:
\begin{equation}
I_{lq} = \mathcal{D}(I_{hq};\phi) = \mathcal{G}\left(\mathcal{P}\left(\mathcal{B}\left(\mathcal{A}\left(\mathcal{O}(I_{hq},m),\alpha\right),\Omega\right)\right),\sigma\right),
\label{eq:degradation}
\end{equation}
where the comprehensive degradation function $\mathcal{D}(\cdot;\phi)$ is parameterized by $\phi=\{m,\alpha,\Omega,\sigma\}$, which correspond to the major variable parameters involved in the target palm layer, environmental layer, and device layer, respectively. The degradation operators in Eq.~\ref{eq:degradation} are described as follows:

\noindent \textbf{Target Palm Layer:} $\mathcal{O}(I_{hq},m)$ denotes the local information loss process at the target palm layer, where $m \in \{0,1\}^{H \times W}$ represents the local information preservation state. Specifically, $\mathcal{O}(I_{hq},m)=I_{hq}\otimes m$, where $\otimes$ denotes the Hadamard product, $m=0$ represents unavailable local regions, and $m=1$ represents preserved regions. Since the real appearance of dirt, sweat, temporary scars, and other local contamination is difficult to synthesize accurately, we do not explicitly model specific contamination patterns. Instead, their possible influence on palmprint structures is uniformly modeled as local information loss through $\mathcal{O}(I_{hq},m)$.
    
\noindent \textbf{Environmental Layer:} $\mathcal{A}(\cdot,\alpha)$ denotes the low-light degradation process, where $\alpha<1$ represents the attenuation of image brightness. For an input image $I$, the low-light degradation is modeled as $\mathcal{A}(I,\alpha)=\alpha I+N_l$, where $N_l$ denotes a weak noise perturbation associated with low-light imaging.
    
\noindent \textbf{Device Layer:} $\mathcal{B}(\cdot,\Omega)$ denotes the motion blur process, where $\Omega$ represents the motion kernel and $\mathcal{B}(I,\Omega)=I*\Omega$, with $*$ denoting the convolution operation. $\mathcal{P}(\cdot)$ represents the Poisson sampling process for modeling signal-dependent noise caused by photon-count fluctuations. Given an input image $I$, the sampling process is defined as $Y\sim\operatorname{Poisson}(\lambda I)$ and $\mathcal{P}(I)=Y/\lambda$, where $\lambda$ denotes the intensity scale used in Poisson sampling. Finally, $\mathcal{G}(\cdot,\sigma)$ denotes the Gaussian noise degradation process, defined as $\mathcal{G}(I,\sigma)=I+N_{\sigma}$, where $N_{\sigma}\sim\mathcal{N}(0,\sigma^{2}I)$ and $\sigma$ denotes the standard deviation of Gaussian noise.

Therefore, the overall cascaded degradation process sequentially includes local information loss at the target palm layer, low-light degradation at the environmental layer, and motion blur, Poisson noise, and Gaussian noise at the device layer.

\subsection{Palm Crease Energy Extraction}

Palmprints contain identity-discriminative topological structures known as palm creases, comprising macroscopic principal lines and microscopic wrinkles. Since complex degradation easily destroys these features, the model requires the guidance of prior knowledge to preserve crucial textures. Hence, we introduce palm crease energy, which reflects the distribution and intensity information of palm creases, making it suitable as prior knowledge to guide model reconstruction.

\begin{figure}[htb]
    \centering
    \includegraphics[width=0.9\columnwidth]{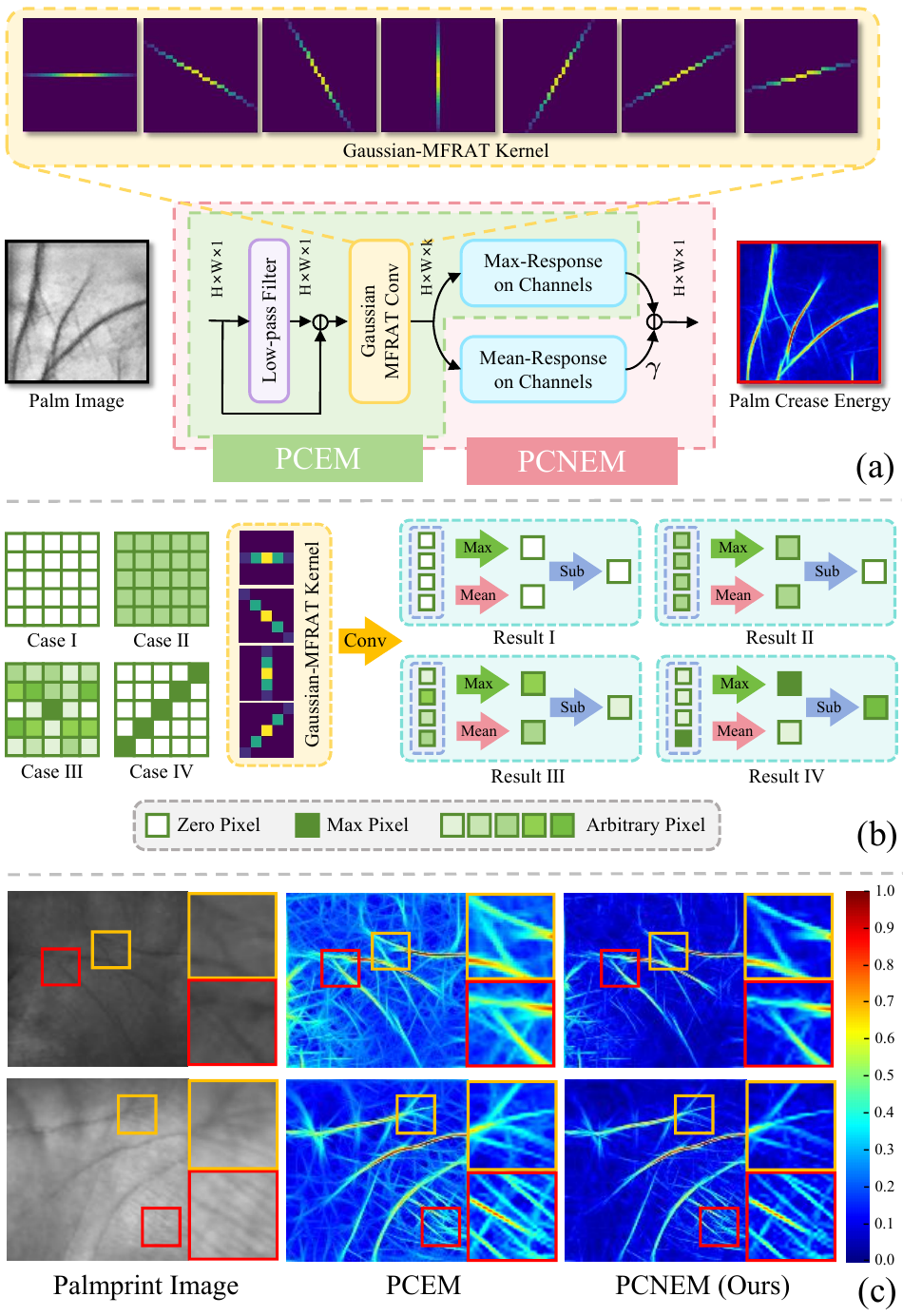}
    \caption{The proposed PCNEM. (a) Overall framework of PCNEM and its core distinction from PCEM; (b) Illustrative examples of the underlying principles of the ENS; (c) Qualitative comparison of the results between PCEM and PCNEM.}
    \label{fig:pcnem}
\end{figure}

Palm Crease Energy Module (PCEM) \cite{jin2024pce} proposes a differentiable palm crease energy extraction method. As illustrated in Fig.~\ref{fig:pcnem}(a), it utilizes Gaussian-MFRAT kernels to extract line features at multiple orientations from the high-frequency palmprint image and employs a maximum response strategy along the channel dimension. The overall process is formulated as follows:
\begin{equation}
I_{pce} = \operatorname{Max}(\operatorname{{F}_{MFRAT}}(\operatorname{{F}_{low}}(I)-I))
\label{eq:pcem}
\end{equation}
where $I \in \mathbb{R}^{H \times W}$ denotes the palmprint gray image, $I_{pce}\in \mathbb{R}^{H \times W}$ is the palm crease energy map, $\operatorname{{F}_{low}}$ denotes the low-pass filter, $\operatorname{{F}_{MFRAT}}$ represents the Gaussian-MFRAT filter, and the function $\operatorname{Max}(\cdot)$ takes the maximum value along the channel dimension.

From the perspective of design motivation, PCEM mainly describes palm crease energy according to the strength of the dominant directional response. This strategy is effective when the background response is weak, as shown in Cases I and IV of Fig.~\ref{fig:pcnem}(b). However, the strength of the dominant response alone cannot indicate whether it is sufficiently distinguishable from the responses of other orientations. Under complex backgrounds, non-target structures may produce strong responses in multiple directions. In this case, a large maximum response may also come from background interference rather than a genuine palm crease, resulting in erroneous energy activations in crease-free regions, as shown in Cases II and III of Fig.~\ref{fig:pcnem}(b).

To address this limitation, we propose the differentiable Palm Crease Neutralized Energy Module (PCNEM) equipped with an Energy Neutralization Strategy (ENS). Unlike PCEM, which mainly focuses on the strength of the dominant directional response, PCNEM further considers the discriminability between the dominant response and the remaining background responses. The design is motivated by the directional response characteristics of palm crease structures. Background interference usually produces relatively similar responses across multiple orientations, whereas a genuine palm crease tends to produce a more prominent response along its dominant orientation. Therefore, the difference between the dominant response and the background responses provides an additional cue for distinguishing palm crease structures from non-target interference.

A direct subtraction of the mean response from the maximum response can suppress responses with weak directional discriminability. However, such a static strategy may also attenuate genuine palm crease energy, because strong palm crease structures can increase the responses of nearby orientations and consequently raise the mean response, as illustrated in Case IV of Fig.~\ref{fig:pcnem}(b). To avoid this problem, we introduce a spatially adaptive modulation coefficient map $\gamma \in \mathbb{R}^{H \times W}$ to dynamically control the degree of energy neutralization. Specifically, when the maximum response is close to the mean response, $\gamma$ approaches $1$, indicating weak discriminability between the dominant and background responses and thus stronger neutralization. In contrast, when the maximum response is clearly dominant over the background responses, $\gamma$ decreases toward $0$, thereby reducing unnecessary suppression of the dominant palm crease response. The PCNEM feature evolution paradigm is formally expressed as:
\begin{equation}
\begin{aligned}
&I' = \operatorname{{F}_{MFRAT}}(\operatorname{{F}_{low}}(I)-I) \\
&I_{pcne} = \operatorname{Max}(I') - \gamma \otimes \operatorname{Mean}(I') \\
&\gamma = p_1(1-\operatorname{N_{linear}}(\operatorname{Max}(I') - \operatorname{Mean}(I')))^{p_2}
\end{aligned}
\label{eq:pcnem}
\end{equation}
where $I_{pcne}\in \mathbb{R}^{H \times W}$ denotes the neutralized palm crease energy map; $\operatorname{Mean}(\cdot)$ represents the channel-wise mean excluding the peak response element; and $\operatorname{N_{linear}}(\cdot)$ denotes per-image min-max normalization over all spatial locations to $[0,1]$. Hyperparameters $p_1$ and $p_2$ control the non-linear decay profile of $\gamma$, and are set to $1$ and $2$ in this paper, respectively.

Fig.~\ref{fig:pcnem}(c) presents a qualitative comparison of the palm crease energy responses extracted by PCEM and PCNEM. Compared with PCEM, PCNEM more effectively suppresses non-target background responses while preserving prominent directional responses of palm crease structures.

\begin{figure*}[htb]
    \centering
    \includegraphics[width=0.87\textwidth]{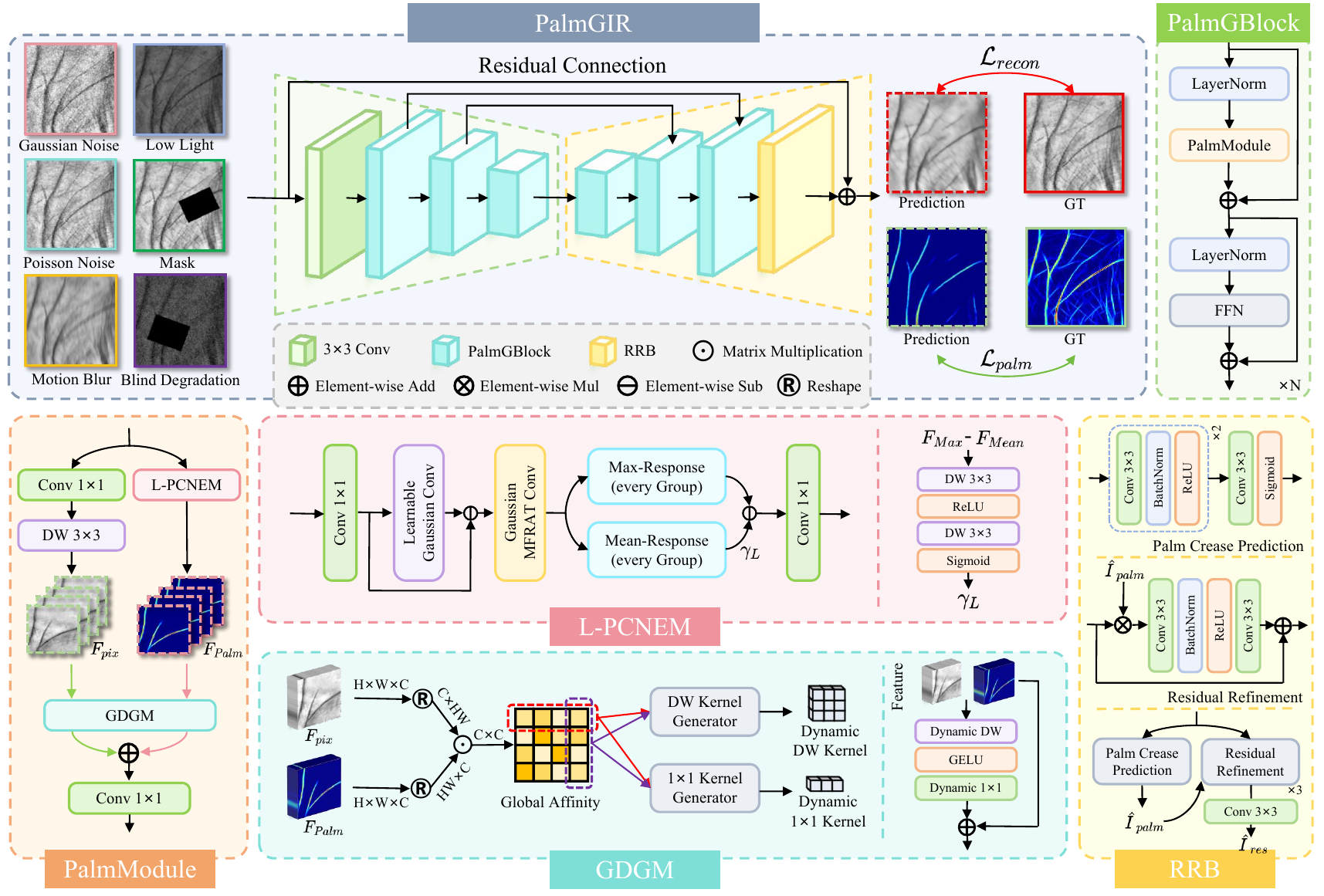} 
    \caption{Overall architecture of PalmGIR. The network follows a standard U-shaped topology, with PalmGBlocks serving as the core processing units. Within each PalmGBlock, a PalmModule decouples features into a deep pixel stream and a deep palm crease stream, which are then guided and aggregated by the GDGM. At the network end, the RRB performs palm crease energy-guided refinement of residual features in a high-dimensional feature space. The whole framework is jointly supervised by high-quality palmprint images and their corresponding palm crease energy.}
    \label{fig:palmgir} 
\end{figure*}

\subsection{Overall Architecture of the PalmGIR}

The overall architecture of our proposed PalmGIR is illustrated in Fig. \ref{fig:palmgir}. The network adopts a standard U-shaped topology to efficiently process multi-scale deep features. Specifically, taking the degraded observation $I_{lq}$ formulated by Eq. \ref{eq:degradation} as input, the network first maps it into shallow features $F_0 \in \mathbb{R}^{H \times W \times C}$ via a simple $3 \times 3$ convolutional layer. Subsequently, $F_0$ is fed into a three-stage encoder-decoder sub-network. In the encoding phase, each stage progressively halves the spatial dimensions of the feature maps while doubling the channel capacity; conversely, the decoding phase performs symmetric operations.

This encoder-decoder network is constructed by a series of PalmGBlocks accompanied by skip connections. The PalmGBlock follows the meta-architecture design of a standard Transformer block\cite{zamir2022restormer}, but creatively replaces the self-attention mechanism with our proposed PalmModule. For a given input feature $F_{in}\in \mathbb{R}^{H \times W \times C}$, the specific computational process of the PalmGBlock can be formulated as:
\begin{equation}
\begin{aligned}
F' &= \operatorname{PM}(\operatorname{LN}(F_{in})) + F_{in}, \\
F_{out} &= \operatorname{FFN}(\operatorname{LN}(F')) + F'.
\end{aligned}
\label{eq:palmgblock}
\end{equation}
where $\operatorname{LN}(\cdot)$ denotes the Layer Normalization operation, $\operatorname{PM}(\cdot)$ represents the computational process executed by the PalmModule, and $\operatorname{FFN}(\cdot)$ is the Feed-Forward Network. $F_{out} \in \mathbb{R}^{H \times W \times C}$ denotes the output feature of the PalmGBlock. At the reconstruction end of the PalmGIR, we utilize the Residual Refinement Block (RRB) to output the residual features and obtain the final results via a global residual connection. The entire training process of the network is jointly supervised by clean palmprint images and their corresponding palm crease response energy extracted by PCNEM.

\subsection{PalmModule}
To effectively enhance palm crease features during image restoration, we design the PalmModule. As shown in Fig. \ref{fig:palmgir}, it decouples features into pixel and deep palm crease streams, employing the Global Dynamic Guidance Module (GDGM) for bidirectional information guidance and efficient aggregation. Specifically, given an input feature $F_{in}$, we extract pixel features via $1 \times 1$ standard and $3 \times 3$ depthwise convolutions, while perceiving and extracting deep palm crease features using the Learnable Palm Crease Neutralized Energy Module (L-PCNEM). These streams then undergo interactive enhancement in GDGM, and the updated features are merged via element-wise addition. Finally, a $1 \times 1$ convolution generates the output feature. The overall process is formulated as:
\begin{equation}
\begin{aligned}
F_{pix}, F_{palm} &= \operatorname{DW}_{3 \times 3}(\operatorname{Conv}_{1 \times 1}(F_{in})), \operatorname{L-PCNEM}(F_{in}), \\
\hat{F}_{pix}, \hat{F}_{palm} &= \operatorname{GDGM}(F_{pix}, F_{palm}), \\
F_{out} &= \operatorname{Conv}_{1 \times 1}(\hat{F}_{pix} + \hat{F}_{palm}).
\end{aligned}
\label{eq:palmmodule}
\end{equation}
where $\operatorname{Conv}(\cdot)$ and $\operatorname{DW}(\cdot)$ denote standard and depthwise convolutions, respectively, and the subscripts indicate their kernel sizes.

\subsection{Learnable PCNEM (L-PCNEM)}
To enable the network to effectively perceive palm crease energy within deep features and facilitate palm crease texture reconstruction, we design a learnable version of the original PCNEM, namely L‑PCNEM. Its pipeline resembles PCNEM: first, a $1 \times 1$ convolution reduces the input channel dimension to decrease computational overhead. Next, a learnable Gaussian module and residual operation extract high-frequency features, followed by Gaussian-MFRAT filtering. Then, maximum response and ENS along the channel dimension generate deep palm crease energy features. Finally, another $1 \times 1$ convolution restores the original channel dimension. The process is formulated as:
\begin{equation}
\begin{aligned}
F' &= \operatorname{Conv}_{1 \times 1}(F_{in}), \\
F'' &= \operatorname{F}_{\operatorname{MFRAT}}(\operatorname{F}_{\operatorname{L-G}}(F') - F'), \\
F_{palm} &= \operatorname{Conv}_{1 \times 1}(\operatorname{Max}(F'') - \gamma_L \otimes \operatorname{Mean}(F'')).
\end{aligned}
\label{eq:l_pcnem}
\end{equation}
where $\operatorname{F}_{\operatorname{MFRAT}}(\cdot)$, $\operatorname{Max}(\cdot)$, $\operatorname{Mean}(\cdot)$ are executed on each channel via group-wise operations, and $\operatorname{F}_{\operatorname{L-G}}(\cdot)$ denotes the learnable Gaussian module. To capture multi-scale low-frequency information, $\operatorname{F}_{\operatorname{L-G}}(\cdot)$ processes features using two Gaussian kernels with different standard deviations, fusing them via concatenation and convolution:
\begin{equation}
\operatorname{F}_{\operatorname{L-G}}(F') = \operatorname{Conv}_{1 \times 1}(\operatorname{Cat}(\operatorname{F}_{\operatorname{G}}^{\sigma_1}(F'), \operatorname{F}_{\operatorname{G}}^{\sigma_2}(F'))),
\label{eq:l_gaussian}
\end{equation}
where $\operatorname{F}_{\operatorname{G}}^{\sigma}$ is a $5 \times 5$ Gaussian filter with standard deviation $\sigma$, and $\operatorname{Cat}(\cdot)$ denotes concatenation. In this study, $\sigma_1$ and $\sigma_2$ are set to $1$ and $2$, respectively.

Notably, the spatially adaptive coefficient map $\gamma_L$ is also automatically learned:
\begin{equation}
\gamma_L = \operatorname{Sigmoid}(\operatorname{DW}_{3\times 3}(\operatorname{ReLU}(\operatorname{DW}_{3 \times 3}(F_{max}-F_{mean})))),
\label{eq:l_gamma}
\end{equation}
where $F_{max}$ and $F_{mean}$ correspond to $\operatorname{Max}(F'')$ and $\operatorname{Mean}(F'')$, respectively, while $\operatorname{ReLU}$ and $\operatorname{Sigmoid}$ are activation functions.

\subsection{Global Dynamic Guidance Module (GDGM)}
Efficient feature fusion is crucial in multi-branch architectures. Although Cross-Attention has proven effective \cite{tan2019lxmert, lu2019vilbert}, its inherent Query–Key/Value asymmetry often biases the network toward a specific feature stream, which is undesirable in our task because the deep pixel feature stream and the deep palm crease feature stream play equally important roles in high-fidelity visual reconstruction and palm crease structure reconstruction, respectively. On the other hand, enforcing symmetric bidirectional attention mechanism inevitably introduces substantial computational overhead. To address these challenges, we design GDGM, a lightweight and efficient bidirectional feature guidance and aggregation module. After GDGM processing, the two feature streams are fused via simple element‑wise addition, enabling balanced bidirectional feature fusion.

GDGM is designed to achieve mutual dynamic guidance between feature streams by exploring global affinities. Given two input feature maps $F_{pix}, F_{palm} \in \mathbb{R}^{H \times W \times C}$, we first compute their global affinity matrix $A \in \mathbb{R}^{C \times C}$:
\begin{equation}
A = \operatorname{N}_{s}(\operatorname{R}(F_{pix})) \odot \operatorname{N}_{s}(\operatorname{R}(F_{palm}))^\top,
\label{eq:affinity}
\end{equation}
where $\operatorname{R}(\cdot)$ denotes the reshape operation that transforms a feature map into a shape of $C \times (HW)$, and $\odot$ denotes matrix multiplication. $\operatorname{N}_{s}(\cdot)$ denotes $L_2$ normalization independently applied to each channel along the spatial dimension of length $HW$. Each element $A_{ij}$ in $A$ measures the global correlation between the $i$-th channel of $F_{pix}$ and the $j$-th channel of $F_{palm}$.

Subsequently, to enable the palm crease feature stream to dynamically guide the pixel feature stream, we employ two independent kernel generators. For the $i$-th channel, the corresponding row vector of the affinity matrix, $a_i=A_{i,:}\in\mathbb{R}^{C}$, is fed into both kernel generators. The depthwise kernel generator maps $a_i$ to a $k^2$-dimensional vector and reshapes it into a channel-specific $k\times k$ dynamic depthwise kernel. The kernels generated for all channels collectively form the dynamic depthwise kernel $\mathcal{W}_{k\times k}\in\mathbb{R}^{C\times1\times k\times k}$. Similarly, the pointwise kernel generator maps $\mathbf{a}_i$ to a $C$-dimensional vector representing the channel-mixing weights for the $i$-th output channel, and the resulting weights collectively form the dynamic pointwise kernel $\mathcal{W}_{1\times1}\in\mathbb{R}^{C\times C\times1\times1}$.
Both kernel generators adopt a two-layer perceptron structure, whose basic computation is formulated as:
\begin{equation}
\mathcal{W}
=
\operatorname{Linear}
\left(
\operatorname{LReLU}
\left(
\operatorname{Linear}(a_i)
\right)
\right),
\label{eq:kernel_generator}
\end{equation}
where $\operatorname{Linear}(\cdot)$ denotes the linear mapping, and $\operatorname{LReLU}(\cdot)$ denotes the LeakyReLU activation function with the negative slope fixed to $0.1$.
Finally, these palm-guided dynamic kernels are used to enhance the original pixel features:
\begin{equation}
\hat{F}_{pix}
=
\operatorname{DyConv}
\left(
\operatorname{GELU}
\left(
\operatorname{DyDW}
\left(
F_{pix},
\mathcal{W}_{k\times k}
\right)
\right),
\mathcal{W}_{1\times1}
\right)
+
F_{pix}.
\label{eq:dynamic_filtering}
\end{equation}
where $\operatorname{DyConv}$ and $\operatorname{DyDW}$ denote dynamic pointwise convolution and dynamic depthwise convolution, respectively. Similarly, by feeding the column vectors of the affinity matrix $A$ into the same kernel generators, the pixel feature stream can dynamically guide the palm crease feature stream, and the corresponding symmetric operation is applied to $F_{palm}$ to obtain $\hat{F}_{palm}$.

\subsection{Residual Refinement Block (RRB)}

Explicit supervision with palm crease energy can benefit both palmprint restoration and downstream recognition. However, directly imposing such supervision at the network output presents two limitations. First, the supervision relies on pseudo palm crease energy maps generated by PCNEM, which may still contain inaccurate responses. Rigid output-level supervision may therefore force the network to fit these pseudo-label errors and consequently affect reconstruction quality \cite{rizve2021defense}. Second, the highly compressed output space has limited representational capacity for modeling fine high-frequency details compared with the high-dimensional feature space \cite{johnson2016perceptual}.

To alleviate these limitations, the proposed RRB shifts the palm crease constraint from the image output space to the high-dimensional residual feature space. Specifically, an auxiliary prediction branch estimates the palm crease energy from the input residual features:
\begin{equation}
\hat{I}_{palm} = \operatorname{Sigmoid}(\operatorname{Conv}_{3 \times 3}(\mathcal{H}_{n}(F_{in}))),
\label{palm_crease_predition}
\end{equation}
where $\mathcal{H}_{n}(\cdot)$ denotes a prediction module composed of $n$ consecutive $\operatorname{Conv}_{3 \times 3}$-$\operatorname{BN}$-$\operatorname{ReLU}$ sequences, and $\hat{I}_{palm} \in \mathbb{R}^{H \times W}$ denotes the predicted palm crease energy map. This prediction branch is supervised by the corresponding pseudo palm crease energy prior.

The predicted energy map is then used as spatial guidance to modulate the residual features:
\begin{equation}
F_{out} = \mathcal{R}_{m}(F_{in} \otimes \hat{I}_{palm}),
\label{residual_refinement}
\end{equation}
where $\mathcal{R}_{m}(\cdot)$ denotes a refinement module composed of $m$ standard residual blocks, each following the computation paradigm of $x + \operatorname{Conv}_{3 \times 3}(\operatorname{ReLU}(\operatorname{BN}(\operatorname{Conv}_{3 \times 3}(x))))$.

By introducing palm crease energy guidance into the high-dimensional residual feature space, the RRB provides explicit spatial modulation while retaining sufficient feature capacity for image reconstruction. Under the joint reconstruction objective, the network can adaptively balance the palm crease prior and image content, reducing excessive dependence on imperfect pseudo-label responses. In this way, the RRB facilitates the preservation of high-frequency palm crease information while maintaining overall reconstruction quality. Finally, a $3 \times 3$ convolution generates the image residual $I_{res} \in \mathbb{R}^{H \times W \times C}$:
\begin{equation}
I_{res} = \operatorname{Conv}_{3 \times 3}(F_{out}).
\label{image_res}
\end{equation}

\subsection{Loss Function}
The overall optimization objective of PalmGIR is jointly formulated by a global reconstruction loss $\mathcal{L}_{recon}$ and a structural palm crease loss $\mathcal{L}_{palm}$. The total loss function $\mathcal{L}_{total}$ is formally defined as:
\begin{equation}
\mathcal{L}_{total} = \lambda_1 \mathcal{L}_{recon}(I_{hq}, \hat{I}_{hq}) + \lambda_2 \mathcal{L}_{palm}(I_{palm}, \hat{I}_{palm}),
\label{loss}
\end{equation}
where $\lambda_1$ and $\lambda_2$ are hyperparameters introduced to balance the weights of the respective supervision signals. In our experiments, both $\mathcal{L}_{recon}$ and $\mathcal{L}_{palm}$ are computed using the $L_1$ loss. $\lambda_1$ and $\lambda_2$ are both set to 1 in this study.

\section{Experiments}
\label{sec:experiments}

\begin{figure}[tb]
    \centering
    \includegraphics[width=\columnwidth]{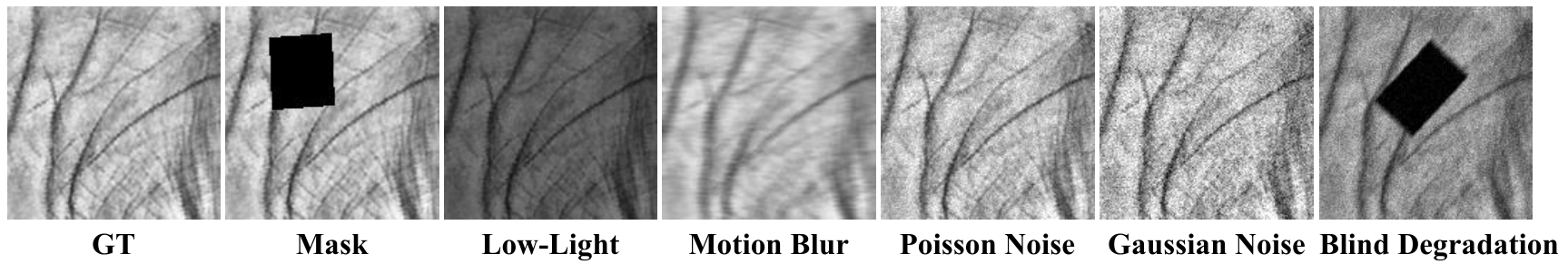} 
    \vspace{-0.6 cm} 
    \caption{An example of a palmprint ROI image and its degraded samples.}
    \label{fig:blinddegradation} 
\end{figure}

\begin{table}[t]
\centering
\caption{Statistics of the palm-disjoint dataset partitions, where IDs denote palm identities.}
\label{tab:dataset_split}

\setlength{\tabcolsep}{4pt}        

\resizebox{\columnwidth}{!}{%
\begin{tabular}{@{}l cc cc cc cc cc@{}}
\toprule
\multirow{2}{*}{Split}
& \multicolumn{2}{c}{IITD}
& \multicolumn{2}{c}{TONGJI}
& \multicolumn{2}{c}{PolyU}
& \multicolumn{2}{c}{CASIA}
& \multicolumn{2}{c}{MDMP} \\
\cmidrule(lr){2-3}
\cmidrule(lr){4-5}
\cmidrule(lr){6-7}
\cmidrule(lr){8-9}
\cmidrule(lr){10-11}

& IDs & Images
& IDs & Images
& IDs & Images
& IDs & Images
& IDs & Images \\
\midrule

Train
& 204 & 1,148
& 480 & 9,600
& 309 & 6,203
& 160 & 1,920
& 800 & 6,400 \\

Test
& 207 & 1,168
& 120 & 2,400
& 77 & 1,549
& 40 & 480
& 200 & 1,600 \\

\bottomrule
\end{tabular}%
}

\end{table}

\subsection{Datasets}
\textbf{IITD Database.} The IIT Delhi (IITD) Touchless Palmprint Database \cite{kumar2006personal} contains contactless palmprint images from 230 subjects. Multiple samples from both hands were collected for each subject. All images were captured in a controlled indoor environment using a ring fluorescent light for illumination. In this study, 2,316 images were selected for experiments.

\textbf{TONGJI Dataset.} The TONGJI Contactless Palmprint Dataset\cite{zhang2017towards} contains 12,000 palmprint images from 300 subjects. For each subject, images from both left and right hands were captured across two sessions, with 10 samples per hand in each session. All images were collected under controlled conditions using a contactless palmprint acquisition device developed by Tongji University.

\textbf{PolyU Database.} The PolyU Palmprint Database\cite{zhang2003online} contains 7,752 palmprint images from 193 subjects. For each subject, images from both left and right hands were captured in two sessions, with about 10 samples per hand per session. All images were collected under controlled conditions using an online palmprint acquisition device developed by The Hong Kong Polytechnic University.

\textbf{CASIA Database.} The CASIA multispectral palmprint database\cite{hao2008multispectral} contains 7,200 images from 100 subjects. For each subject, left and right hand images were captured under different spectral conditions, with six samples per hand. The spectral range spans from visible to near‑infrared. All images were collected under controlled conditions using a contactless multispectral palmprint acquisition device developed by the Institute of Automation, Chinese Academy of Sciences.

Following the standard protocol in this field \cite{zhang2003online}, we extract the central ROI from all datasets and normalize the spatial resolution to $128 \times 128$. The corresponding degraded observations are then generated according to Eq.~\ref{eq:degradation}. Fig.~\ref{fig:blinddegradation} presents visual examples of an original high-quality palmprint ROI and its degraded versions. Our experimental evaluation includes two settings. 1) \textit{Single-dataset evaluation}: Models are evaluated separately on IITD, TONGJI, PolyU, and CASIA. For IITD, the left-hand subset is used for training, while the right-hand subset is reserved for testing, ensuring that the palm identities in the two partitions are mutually exclusive. For TONGJI, PolyU, and CASIA, the data are divided into training and testing sets at the palm-identity level with a ratio of 8:2, where only the blue-light and white-light subsets of CASIA are used. All images belonging to the same palm identity are assigned exclusively to either the training or testing set, ensuring that no palm identity appears in both partitions. 2) \textit{Multi-Domain Mixed Palmprint (MDMP) evaluation}: To evaluate restoration robustness across heterogeneous palmprint data from different acquisition sources, we construct the MDMP dataset by sampling 2,000 images from each of IITD, TONGJI, PolyU, and CASIA while preserving palm-identity groups. The resulting MDMP dataset is further divided into training and testing sets at the palm-identity level with a ratio of 8:2, such that all images belonging to the same palm identity are assigned to the same partition and no palm identity is shared between the two subsets. The detailed numbers of palm identities and images in each partition are summarized in Table~\ref{tab:dataset_split}.

\subsection{Implementation Details}
All experiments are implemented using the PyTorch framework on a single NVIDIA RTX 4090 GPU. The model is trained with the AdamW optimizer for 150 epochs using a batch size of 8. The initial learning rate is set to $2 \times 10^{-4}$, the weight decay is $1 \times 10^{-5}$, and the momentum parameters are configured as $\beta_1=0.9$ and $\beta_2=0.999$. The learning rate is regulated by a cosine annealing scheduler combined with a 15-epoch warm-up strategy, reaching a minimum learning rate of $1 \times 10^{-7}$.

In the proposed model, the three encoder-decoder stages contain 3, 3, and 6 PalmGBlocks, respectively. The initial channel dimension is set to 48 and is doubled at each subsequent stage. For the PCNEM, the Gaussian-MFRAT kernel size is $31 \times 31$ spanning 18 orientations from 0° to 170° with a 10° step interval. Alternatively, the L-PCNEM utilizes 12 orientations with a 15° interval, assigning kernel sizes of 31, 15, and 7 across the hierarchical stages. The dynamic depthwise convolution kernels in the GDGM are uniformly sized at $5 \times 5$. The prediction and refinement modules of the RRB contain 2 and 3 residual blocks, respectively. 

The degraded observation images feature two configurations: single degradation and composite blind degradation. For single degradation, one of the five degradation types, including local information loss, low-light degradation, motion blur, Poisson noise, and Gaussian noise, is uniformly selected with a probability of $0.2$. The degradation parameters are randomly sampled as follows: $\alpha \in [0.6, 0.9]$ for low-light degradation, where $N_l \sim \mathcal{N}(0,0.01^2 I)$ is used as a weak Gaussian perturbation; $\sigma \in [0.02, 0.05]$ for additive Gaussian noise; the motion kernel size $k$ is selected from $\{3,5,7\}$ and the motion angle $\theta$ is randomly sampled from $[0^\circ,180^\circ)$. Specifically, a horizontal linear kernel is first constructed as $K_k(i,j)=\frac{1}{k}$ when $i=\frac{k-1}{2}$ and $K_k(i,j)=0$ otherwise, and the final motion kernel is obtained by rotation and normalization as $\Omega_{k,\theta}=\mathcal{R}_{\theta}(K_k)/\sum_{i,j}\mathcal{R}_{\theta}(K_k)_{i,j}$, where $\mathcal{R}_{\theta}(\cdot)$ denotes rotation by angle $\theta$. The Poisson noise is generated through signal-dependent Poisson sampling with a fixed intensity scale of $\lambda=255$. For local information loss, the rectangular mask area ratio ranges from $0.05$ to $0.1$. For composite blind degradation, low-light degradation, motion blur, Poisson noise, and Gaussian noise are sequentially applied following the degradation order defined in Eq.~\ref{eq:degradation}, while local information loss is independently triggered with a probability of $0.3$. The corresponding degradation parameters are independently resampled for each image. All input images are normalized to $[0,1]$ by directly dividing the original pixel values by $255$, and the degraded images are subsequently clipped to $[0,1]$ to ensure a valid intensity range.

All experiments are independently conducted using three different random seeds. Unless otherwise specified, the results reported in the experimental tables are averaged over the three runs.

\subsection{Comparative Methods and Metrics}
To comprehensively evaluate the performance of the proposed method, we categorize the state-of-the-art baselines into two groups. The first group consists of models specifically designed for degraded palmprint images, including GUNet~\cite{kaijun2024gunet}, DHA~\cite{wang2024dense}, and PalmMamba~\cite{wang2025palmmamba}. The second group comprises advanced general-purpose image restoration models for blind degradation, including MoCE-IR~\cite{zamfir2025complexity}, BioIR~\cite{cui2026bioinspired}, and HOGformer~\cite{wu2026gradient}.
For a fair comparison, all baseline methods are retrained using the same palm-disjoint data partitions and degradation settings as PalmGIR and are evaluated on the same test sets under a unified training configuration. Except for method-specific loss terms specially designed for individual baselines (e.g., the HOG loss in HOGformer), the generic reconstruction loss is uniformly set to $L_1$ loss.
For quantitative evaluation, we employ Peak Signal-to-Noise Ratio (PSNR) and Structural Similarity (SSIM) as the primary restoration metrics. Higher PSNR and SSIM values indicate better reconstruction quality.

\subsection{Experimental Results}
Table~\ref{tab:comparison} reports the quantitative evaluation results under multi-dimensional degradation scenarios, with the best and second-best metrics highlighted in \textbf{bold} and {\ul underlined} formats, respectively. Overall, PalmGIR achieves competitive restoration performance across all benchmarks. Under various single-degradation settings, PalmGIR consistently achieves competitive results and obtains the best or second-best performance in many cases. More importantly, under the more challenging composite blind degradation, PalmGIR achieves the best PSNR and SSIM across all five datasets. Specifically, compared with the strongest competing results, PalmGIR improves the PSNR by 0.13 dB, 0.29 dB, 0.12 dB, 0.07 dB, and 0.27 dB on IITD, TONGJI, PolyU, CASIA, and MDMP, respectively, together with corresponding SSIM improvements of 0.0015, 0.0021, 0.0026, 0.0013, and 0.0046. These results demonstrate the effectiveness and robustness of PalmGIR under complex blind degradation conditions. In addition, the computational complexity of different methods is reported in Table~\ref{tab:complexity} for reference.

\begin{figure*}[htb]
    \centering
    \includegraphics[width=0.90\textwidth]{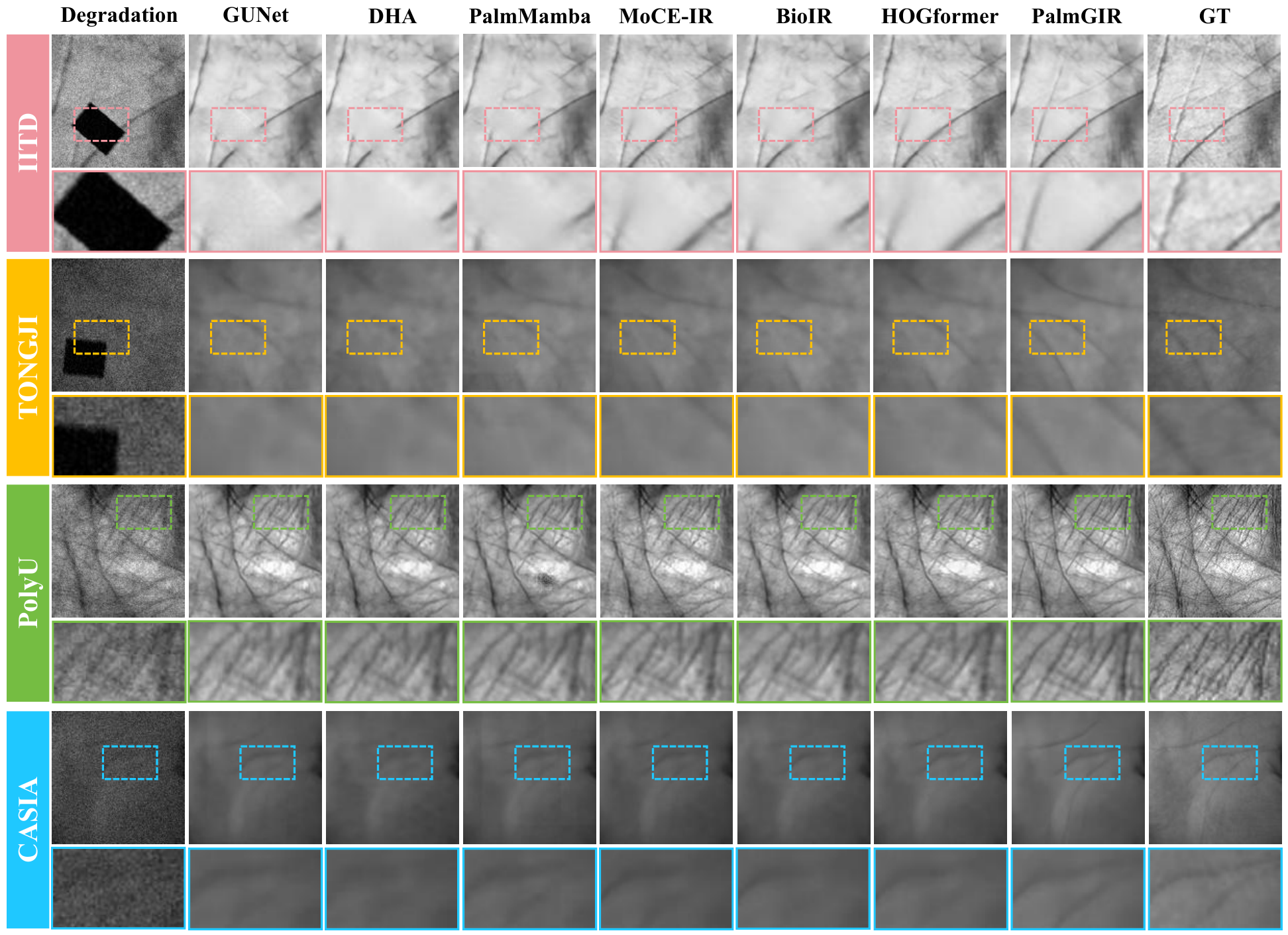} 
    \caption{Qualitative comparison of different restoration methods on the MDMP dataset. For each subset, the first row shows the full palmprint ROI images, while the second row shows the corresponding locally magnified patches for detailed comparison.}
\label{fig:mdmp_visualization}
\end{figure*}

Fig.~\ref{fig:mdmp_visualization} presents qualitative results on the MDMP dataset, which combines multiple sub-datasets collected under different domains and acquisition conditions, representing a challenging heterogeneous multi-domain blind-degradation setting. For each sub-dataset, the first row shows the full palmprint ROI images, while the second row displays the corresponding locally magnified patches for detailed comparison. It can be clearly observed that PalmGIR produces visually favorable restoration results, particularly in recovering principal lines and fine wrinkle textures. Specifically, PalmGIR more accurately and clearly restores principal lines and wrinkle textures, and is able to reconstruct masked or severely degraded regions with more reasonable and structurally consistent results.

\begin{table*}[t]
\centering
\caption{Quantitative comparison of palmprint image restoration results, reported as mean $\pm$ standard deviation over three independent runs. The best and second-best results are highlighted in \textbf{bold} and \uline{underlined}, respectively.}
\label{tab:comparison}
\resizebox{\textwidth}{!}{%
\begin{tabular}{lll cccccccccc}
\toprule
\multirow{2}{*}{Degradation} & \multirow{2}{*}{Method} & \multirow{2}{*}{Venue}
& \multicolumn{2}{c}{IITD}
& \multicolumn{2}{c}{TONGJI}
& \multicolumn{2}{c}{PolyU}
& \multicolumn{2}{c}{CASIA}
& \multicolumn{2}{c}{MDMP} \\
\cmidrule(lr){4-5}
\cmidrule(lr){6-7}
\cmidrule(lr){8-9}
\cmidrule(lr){10-11}
\cmidrule(lr){12-13}
& & & PSNR$\uparrow$ & SSIM$\uparrow$
& PSNR$\uparrow$ & SSIM$\uparrow$
& PSNR$\uparrow$ & SSIM$\uparrow$
& PSNR$\uparrow$ & SSIM$\uparrow$
& PSNR$\uparrow$ & SSIM$\uparrow$ \\
\midrule

\multirow{7}{*}{Gaussian Noise}
& GUNet & SIVP 2024
& $34.03 \pm 0.03$ & $0.9312 \pm 0.0005$
& $39.78 \pm 0.03$ & $0.9374 \pm 0.0003$
& $30.83 \pm 0.03$ & \second{0.9081 \pm 0.0005}
& $40.46 \pm 0.03$ & $0.9385 \pm 0.0004$
& $36.31 \pm 0.02$ & $0.9291 \pm 0.0003$ \\

& DHA & TSMCS 2024
& $33.75 \pm 0.04$ & $0.9308 \pm 0.0002$
& $39.25 \pm 0.01$ & $0.9338 \pm 0.0002$
& $30.67 \pm 0.04$ & $0.9047 \pm 0.0004$
& $39.93 \pm 0.02$ & $0.9371 \pm 0.0006$
& $35.79 \pm 0.01$ & $0.9261 \pm 0.0002$ \\

& PalmMamba & TMM 2025
& \second{34.13 \pm 0.03} & $0.9335 \pm 0.0005$
& $38.96 \pm 0.02$ & $0.9307 \pm 0.0004$
& \second{30.84 \pm 0.03} & $0.9076 \pm 0.0006$
& $40.67 \pm 0.03$ & $0.9404 \pm 0.0006$
& \second{36.39 \pm 0.03} & $0.9297 \pm 0.0002$ \\

& MoCE-IR & CVPR 2025
& $34.12 \pm 0.02$ & $0.9339 \pm 0.0004$
& \best{40.00 \pm 0.01} & \best{0.9407 \pm 0.0002}
& $30.82 \pm 0.02$ & $0.9077 \pm 0.0006$
& \best{41.05 \pm 0.01} & \second{0.9446 \pm 0.0005}
& $36.31 \pm 0.03$ & $0.9296 \pm 0.0004$ \\

& BioIR & NeurIPS 2025
& $33.77 \pm 0.03$ & $0.9311 \pm 0.0004$
& $39.95 \pm 0.02$ & $0.9400 \pm 0.0002$
& $30.14 \pm 0.01$ & $0.9017 \pm 0.0005$
& $40.98 \pm 0.02$ & $0.9432 \pm 0.0005$
& $36.11 \pm 0.02$ & $0.9277 \pm 0.0003$ \\

& HOGformer & AAAI 2026
& \best{34.17 \pm 0.01} & \second{0.9341 \pm 0.0006}
& $39.91 \pm 0.03$ & $0.9395 \pm 0.0001$
& $30.79 \pm 0.04$ & $0.9072 \pm 0.0005$
& \second{41.03 \pm 0.03} & $0.9443 \pm 0.0004$
& $36.32 \pm 0.01$ & \second{0.9298 \pm 0.0003} \\

\rowcolor{gray!15}\cellcolor{white}
& \multicolumn{2}{l}{\textbf{PalmGIR (Ours)}}
& \second{34.13 \pm 0.02} & \best{0.9343 \pm 0.0003}
& \second{39.97 \pm 0.02} & \best{0.9407 \pm 0.0001}
& \best{30.93 \pm 0.02} & \best{0.9083 \pm 0.0004}
& \second{41.03 \pm 0.02} & \best{0.9447 \pm 0.0003}
& \best{36.53 \pm 0.02} & \best{0.9325 \pm 0.0002} \\
\midrule

\multirow{7}{*}{Poisson Noise}
& GUNet & SIVP 2024
& $31.97 \pm 0.03$ & $0.8962 \pm 0.0005$
& $38.51 \pm 0.03$ & $0.9202 \pm 0.0004$
& $29.03 \pm 0.03$ & $0.8667 \pm 0.0001$
& $40.42 \pm 0.03$ & $0.9366 \pm 0.0004$
& $34.97 \pm 0.03$ & $0.9053 \pm 0.0002$ \\

& DHA & TSMCS 2024
& $31.84 \pm 0.03$ & $0.8946 \pm 0.0004$
& $38.06 \pm 0.02$ & $0.9165 \pm 0.0003$
& $28.92 \pm 0.01$ & $0.8629 \pm 0.0004$
& $39.70 \pm 0.03$ & $0.9345 \pm 0.0004$
& $34.52 \pm 0.01$ & $0.9023 \pm 0.0003$ \\

& PalmMamba & TMM 2025
& $32.04 \pm 0.02$ & $0.8970 \pm 0.0007$
& $37.94 \pm 0.03$ & $0.9122 \pm 0.0005$
& \second{29.05 \pm 0.04} & $0.8664 \pm 0.0003$
& $40.52 \pm 0.02$ & $0.9378 \pm 0.0003$
& \second{35.04 \pm 0.02} & $0.9061 \pm 0.0004$ \\

& MoCE-IR & CVPR 2025
& \second{32.06 \pm 0.01} & $0.8981 \pm 0.0001$
& \best{38.76 \pm 0.02} & \best{0.9247 \pm 0.0003}
& $29.04 \pm 0.04$ & \second{0.8671 \pm 0.0002}
& \best{40.77 \pm 0.02} & \second{0.9413 \pm 0.0005}
& $35.02 \pm 0.02$ & \second{0.9067 \pm 0.0001} \\

& BioIR & NeurIPS 2025
& $31.86 \pm 0.02$ & $0.8954 \pm 0.0003$
& $38.71 \pm 0.02$ & $0.9238 \pm 0.0002$
& $28.60 \pm 0.02$ & $0.8602 \pm 0.0003$
& $40.66 \pm 0.01$ & $0.9409 \pm 0.0003$
& $34.87 \pm 0.03$ & $0.9041 \pm 0.0002$ \\

& HOGformer & AAAI 2026
& \best{32.08 \pm 0.01} & \second{0.8982 \pm 0.0002}
& $38.69 \pm 0.01$ & $0.9235 \pm 0.0004$
& \second{29.05 \pm 0.03} & \second{0.8671 \pm 0.0004}
& $40.76 \pm 0.03$ & $0.9411 \pm 0.0003$
& $35.03 \pm 0.01$ & $0.9061 \pm 0.0003$ \\

\rowcolor{gray!15}\cellcolor{white}
& \multicolumn{2}{l}{\textbf{PalmGIR (Ours)}}
& $32.05 \pm 0.02$ & \best{0.8991 \pm 0.0001}
& \second{38.74 \pm 0.01} & \best{0.9247 \pm 0.0002}
& \best{29.07 \pm 0.01} & \best{0.8677 \pm 0.0002}
& \best{40.77 \pm 0.02} & \best{0.9418 \pm 0.0003}
& \best{35.19 \pm 0.01} & \best{0.9091 \pm 0.0002} \\
\midrule

\multirow{7}{*}{Motion Blur}
& GUNet & SIVP 2024
& $32.15 \pm 0.02$ & $0.8942 \pm 0.0004$
& $45.06 \pm 0.04$ & $0.9713 \pm 0.0004$
& $26.69 \pm 0.03$ & $0.7503 \pm 0.0016$
& $46.18 \pm 0.28$ & $0.9749 \pm 0.0012$
& $39.61 \pm 0.01$ & $0.9168 \pm 0.0021$ \\

& DHA & TSMCS 2024
& $31.88 \pm 0.04$ & $0.8919 \pm 0.0002$
& $43.28 \pm 0.02$ & $0.9686 \pm 0.0004$
& $26.71 \pm 0.02$ & $0.7824 \pm 0.0017$
& $43.64 \pm 0.24$ & $0.9725 \pm 0.0014$
& $38.46 \pm 0.23$ & $0.9141 \pm 0.0016$ \\

& PalmMamba & TMM 2025
& $32.21 \pm 0.03$ & $0.8952 \pm 0.0002$
& $44.77 \pm 0.02$ & $0.9630 \pm 0.0005$
& $27.17 \pm 0.03$ & $0.7771 \pm 0.0017$
& $46.18 \pm 0.21$ & $0.9749 \pm 0.0011$
& $39.64 \pm 0.15$ & $0.9192 \pm 0.0023$ \\

& MoCE-IR & CVPR 2025
& $32.16 \pm 0.03$ & \second{0.8975 \pm 0.0002}
& \best{50.28 \pm 0.02} & \best{0.9925 \pm 0.0002}
& $30.62 \pm 0.01$ & $0.9059 \pm 0.0014$
& $47.06 \pm 0.21$ & \second{0.9780 \pm 0.0013}
& $40.02 \pm 0.19$ & $0.9294 \pm 0.0017$ \\

& BioIR & NeurIPS 2025
& $31.83 \pm 0.02$ & $0.8936 \pm 0.0003$
& $45.21 \pm 0.05$ & $0.9722 \pm 0.0004$
& $29.16 \pm 0.03$ & $0.8764 \pm 0.0015$
& $46.88 \pm 0.24$ & $0.9779 \pm 0.0014$
& $39.41 \pm 0.22$ & $0.9200 \pm 0.0018$ \\

& HOGformer & AAAI 2026
& \second{32.32 \pm 0.03} & $0.8973 \pm 0.0002$
& $47.44 \pm 0.04$ & $0.9839 \pm 0.0003$
& \second{30.66 \pm 0.02} & \second{0.9086 \pm 0.0016}
& \second{47.10 \pm 0.19} & $0.9779 \pm 0.0014$
& \second{40.16 \pm 0.19} & \second{0.9368 \pm 0.0015} \\

\rowcolor{gray!15}\cellcolor{white}
& \multicolumn{2}{l}{\textbf{PalmGIR (Ours)}}
& \best{33.05 \pm 0.02} & \best{0.9147 \pm 0.0004}
& \second{49.12 \pm 0.03} & \second{0.9907 \pm 0.0004}
& \best{30.68 \pm 0.02} & \best{0.9098 \pm 0.0012}
& \best{47.27 \pm 0.16} & \best{0.9818 \pm 0.0011}
& \best{40.76 \pm 0.17} & \best{0.9415 \pm 0.0018} \\
\midrule

\multirow{7}{*}{Low-Light}
& GUNet & SIVP 2024
& $35.08 \pm 0.16$ & $0.9768 \pm 0.0007$
& $28.86 \pm 0.05$ & $0.9604 \pm 0.0002$
& $35.28 \pm 0.04$ & $0.9802 \pm 0.0002$
& $32.41 \pm 0.17$ & $0.9609 \pm 0.0008$
& $32.72 \pm 0.03$ & $0.9683 \pm 0.0003$ \\

& DHA & TSMCS 2024
& $35.45 \pm 0.08$ & $0.9765 \pm 0.0005$
& $28.57 \pm 0.06$ & $0.9570 \pm 0.0003$
& \second{35.46 \pm 0.03} & $0.9792 \pm 0.0002$
& $33.31 \pm 0.12$ & $0.9612 \pm 0.0007$
& \best{33.22 \pm 0.07} & $0.9695 \pm 0.0002$ \\

& PalmMamba & TMM 2025
& $35.21 \pm 0.12$ & $0.9775 \pm 0.0007$
& $28.68 \pm 0.04$ & $0.9583 \pm 0.0002$
& $35.33 \pm 0.02$ & $0.9803 \pm 0.0004$
& $32.28 \pm 0.15$ & $0.9586 \pm 0.0007$
& $32.82 \pm 0.02$ & $0.9693 \pm 0.0003$ \\

& MoCE-IR & CVPR 2025
& \second{35.48 \pm 0.10} & \second{0.9790 \pm 0.0004}
& $29.19 \pm 0.08$ & \second{0.9645 \pm 0.0002}
& \best{35.50 \pm 0.02} & \best{0.9815 \pm 0.0001}
& \second{33.40 \pm 0.15} & $0.9624 \pm 0.0006$
& $32.66 \pm 0.07$ & $0.9712 \pm 0.0001$ \\

& BioIR & NeurIPS 2025
& $34.78 \pm 0.18$ & $0.9785 \pm 0.0003$
& \second{29.26 \pm 0.04} & $0.9625 \pm 0.0003$
& $31.09 \pm 0.02$ & $0.9773 \pm 0.0002$
& $32.88 \pm 0.08$ & $0.9565 \pm 0.0009$
& $31.75 \pm 0.06$ & $0.9701 \pm 0.0003$ \\

& HOGformer & AAAI 2026
& $35.42 \pm 0.12$ & \best{0.9793 \pm 0.0004}
& \best{29.47 \pm 0.05} & $0.9630 \pm 0.0001$
& $35.35 \pm 0.02$ & \second{0.9811 \pm 0.0001}
& $33.38 \pm 0.23$ & \second{0.9634 \pm 0.0008}
& $32.44 \pm 0.05$ & \second{0.9714 \pm 0.0002} \\

\rowcolor{gray!15}\cellcolor{white}
& \multicolumn{2}{l}{\textbf{PalmGIR (Ours)}}
& \best{35.92 \pm 0.07} & \second{0.9790 \pm 0.0006}
& $29.20 \pm 0.06$ & \best{0.9658 \pm 0.0002}
& $35.33 \pm 0.02$ & \second{0.9811 \pm 0.0003}
& \best{33.88 \pm 0.23} & \best{0.9651 \pm 0.0005}
& \second{32.97 \pm 0.03} & \best{0.9723 \pm 0.0001} \\
\midrule

\multirow{7}{*}{Mask}
& GUNet & SIVP 2024
& $32.18 \pm 0.08$ & $0.9482 \pm 0.0010$
& $42.34 \pm 0.18$ & $0.9804 \pm 0.0005$
& $31.84 \pm 0.04$ & $0.9403 \pm 0.0002$
& $43.63 \pm 0.25$ & $0.9802 \pm 0.0006$
& $38.12 \pm 0.07$ & $0.9642 \pm 0.0002$ \\

& DHA & TSMCS 2024
& $30.28 \pm 0.10$ & $0.9361 \pm 0.0006$
& $40.93 \pm 0.16$ & $0.9723 \pm 0.0004$
& $31.59 \pm 0.03$ & $0.9383 \pm 0.0001$
& $42.55 \pm 0.22$ & $0.9757 \pm 0.0009$
& $36.98 \pm 0.06$ & $0.9602 \pm 0.0003$ \\

& PalmMamba & TMM 2025
& $32.27 \pm 0.08$ & \second{0.9490 \pm 0.0008}
& $42.49 \pm 0.12$ & $0.9734 \pm 0.0007$
& $31.88 \pm 0.03$ & $0.9408 \pm 0.0003$
& $44.56 \pm 0.20$ & $0.9815 \pm 0.0009$
& $38.18 \pm 0.03$ & $0.9647 \pm 0.0001$ \\

& MoCE-IR & CVPR 2025
& $32.32 \pm 0.07$ & $0.9480 \pm 0.0004$
& \best{44.24 \pm 0.12} & \best{0.9849 \pm 0.0005}
& \best{32.66 \pm 0.03} & \second{0.9451 \pm 0.0002}
& \best{45.62 \pm 0.15} & \second{0.9839 \pm 0.0005}
& \second{38.61 \pm 0.07} & \second{0.9662 \pm 0.0003} \\

& BioIR & NeurIPS 2025
& $32.43 \pm 0.10$ & $0.9460 \pm 0.0009$
& $43.23 \pm 0.15$ & $0.9828 \pm 0.0007$
& $32.41 \pm 0.01$ & $0.9435 \pm 0.0001$
& $44.97 \pm 0.17$ & $0.9829 \pm 0.0007$
& $38.48 \pm 0.05$ & \second{0.9662 \pm 0.0003} \\

& HOGformer & AAAI 2026
& \best{32.56 \pm 0.06} & \best{0.9504 \pm 0.0008}
& $43.82 \pm 0.16$ & $0.9839 \pm 0.0004$
& \second{32.61 \pm 0.03} & $0.9448 \pm 0.0002$
& \second{45.61 \pm 0.16} & \best{0.9842 \pm 0.0007}
& $38.42 \pm 0.04$ & $0.9658 \pm 0.0001$ \\

\rowcolor{gray!15}\cellcolor{white}
& \multicolumn{2}{l}{\textbf{PalmGIR (Ours)}}
& \second{32.53 \pm 0.06} & $0.9483 \pm 0.0009$
& \second{44.04 \pm 0.17} & \second{0.9843 \pm 0.0004}
& $32.60 \pm 0.01$ & \best{0.9454 \pm 0.0002}
& $44.94 \pm 0.14$ & $0.9823 \pm 0.0006$
& \best{39.27 \pm 0.05} & \best{0.9689 \pm 0.0002} \\
\midrule

\multirow{7}{*}{Blind Degradation}
& GUNet & SIVP 2024
& $26.70 \pm 0.04$ & $0.7491 \pm 0.0007$
& $27.12 \pm 0.06$ & $0.8606 \pm 0.0006$
& $23.00 \pm 0.02$ & $0.5180 \pm 0.0005$
& $30.05 \pm 0.16$ & $0.8902 \pm 0.0003$
& $26.85 \pm 0.03$ & $0.7491 \pm 0.0002$ \\

& DHA & TSMCS 2024
& $26.66 \pm 0.02$ & $0.7473 \pm 0.0004$
& \second{27.67 \pm 0.04} & $0.8641 \pm 0.0004$
& \second{23.22 \pm 0.03} & $0.5190 \pm 0.0009$
& $30.64 \pm 0.15$ & $0.8984 \pm 0.0002$
& \second{27.18 \pm 0.04} & $0.7493 \pm 0.0001$ \\

& PalmMamba & TMM 2025
& $26.76 \pm 0.02$ & $0.7523 \pm 0.0005$
& $27.35 \pm 0.04$ & $0.8612 \pm 0.0005$
& $23.13 \pm 0.02$ & $0.5250 \pm 0.0004$
& $30.16 \pm 0.18$ & $0.8956 \pm 0.0004$
& $26.92 \pm 0.04$ & $0.7510 \pm 0.0003$ \\

& MoCE-IR & CVPR 2025
& \second{27.15 \pm 0.03} & \second{0.7689 \pm 0.0006}
& $27.34 \pm 0.04$ & \second{0.8703 \pm 0.0003}
& $23.13 \pm 0.02$ & \second{0.5371 \pm 0.0006}
& $30.82 \pm 0.17$ & \second{0.9027 \pm 0.0003}
& $27.15 \pm 0.03$ & \second{0.7651 \pm 0.0002} \\

& BioIR & NeurIPS 2025
& $26.83 \pm 0.02$ & $0.7644 \pm 0.0003$
& $27.58 \pm 0.04$ & $0.8691 \pm 0.0004$
& $23.09 \pm 0.01$ & $0.5367 \pm 0.0009$
& \second{30.88 \pm 0.18} & $0.9005 \pm 0.0004$
& $27.08 \pm 0.03$ & $0.7604 \pm 0.0002$ \\

& HOGformer & AAAI 2026
& $26.93 \pm 0.03$ & $0.7652 \pm 0.0005$
& $27.50 \pm 0.05$ & $0.8693 \pm 0.0006$
& $23.11 \pm 0.03$ & $0.5369 \pm 0.0005$
& $30.81 \pm 0.22$ & $0.9006 \pm 0.0004$
& $27.16 \pm 0.07$ & $0.7643 \pm 0.0003$ \\

\rowcolor{gray!15}\cellcolor{white}
& \multicolumn{2}{l}{\textbf{PalmGIR (Ours)}}
& \best{27.28 \pm 0.03} & \best{0.7704 \pm 0.0004}
& \best{27.96 \pm 0.05} & \best{0.8724 \pm 0.0003}
& \best{23.34 \pm 0.01} & \best{0.5397 \pm 0.0007}
& \best{30.95 \pm 0.15} & \best{0.9040 \pm 0.0004}
& \best{27.45 \pm 0.06} & \best{0.7697 \pm 0.0002} \\
\bottomrule
\end{tabular}%
}
\end{table*}

\begin{table}[t]
\centering
\caption{Computational complexity comparison of different restoration methods on $128\times128$ input images using an NVIDIA RTX 4090 GPU.}
\label{tab:complexity}
\resizebox{0.7\columnwidth}{!}{%
\begin{tabular}{lccc}
\toprule
Method & Params (M)$\downarrow$ & GFLOPs$\downarrow$ & Time (ms)$\downarrow$ \\
\midrule
GUNet       & 32.16 & 15.52 & 4.61  \\
DHA         & 1.99  & 10.41  & 5.83  \\
PalmMamba   & 72.34 & 34.87 & 16.24  \\
MoCE-IR     & 11.47 & 11.24 & 21.46  \\
BioIR       & 7.28  & 20.10 & 13.95  \\
HOGformer   & 16.64 & 24.51 & 45.22 \\

\rowcolor{gray!15}
\textbf{PalmGIR (Ours)}
            & 8.19 & 19.13 & 16.97 \\
\bottomrule
\end{tabular}%
}
\end{table}

\subsection{Palmprint Recognition Evaluation}
\begin{table*}[h]
\centering
\caption{Palmprint recognition performance of different restoration methods on blind degraded palmprint images under the unseen-identity protocol. Rank-1 accuracy (ACC), EER, and TAR at FAR=$10^{-3}$ are reported as mean $\pm$ standard deviation in percentages (\%).}
\label{tab:open_set_recognition}
\resizebox{\textwidth}{!}{%
\begin{tabular}{ll ccc ccc ccc ccc ccc}
\toprule
\multirow{2}{*}{Recognizer}
& \multirow{2}{*}{Method}
& \multicolumn{3}{c}{IITD}
& \multicolumn{3}{c}{TONGJI}
& \multicolumn{3}{c}{PolyU}
& \multicolumn{3}{c}{CASIA}
& \multicolumn{3}{c}{MDMP} \\
\cmidrule(lr){3-5}
\cmidrule(lr){6-8}
\cmidrule(lr){9-11}
\cmidrule(lr){12-14}
\cmidrule(lr){15-17}

&
& ACC$\uparrow$ & EER$\downarrow$ & TAR$\uparrow$
& ACC$\uparrow$ & EER$\downarrow$ & TAR$\uparrow$
& ACC$\uparrow$ & EER$\downarrow$ & TAR$\uparrow$
& ACC$\uparrow$ & EER$\downarrow$ & TAR$\uparrow$
& ACC$\uparrow$ & EER$\downarrow$ & TAR$\uparrow$ \\
\midrule

\multirow{9}{*}{SF2Net}

& GT
& $99.57 \pm 0.00$ & $1.10 \pm 0.00$ & $98.70 \pm 0.00$
& $100.00 \pm 0.00$ & $0.53 \pm 0.00$ & $98.69 \pm 0.00$
& $100.00 \pm 0.00$ & $1.16 \pm 0.00$ & $96.43 \pm 0.00$
& $100.00 \pm 0.00$ & $1.95 \pm 0.00$ & $92.30 \pm 0.00$
& $98.75 \pm 0.00$ & $1.96 \pm 0.00$ & $94.64 \pm 0.00$ \\

& Blind Degradation
& $94.72 \pm 0.00$ & $3.44 \pm 0.00$ & $91.35 \pm 0.00$
& $74.10 \pm 0.00$ & $13.78 \pm 0.00$ & $61.55 \pm 0.00$
& $97.20 \pm 0.00$ & $5.09 \pm 0.00$ & $76.98 \pm 0.00$
& $71.26 \pm 0.00$ & $13.46 \pm 0.00$ & $51.53 \pm 0.00$
& $74.58 \pm 0.00$ & $12.26 \pm 0.00$ & $61.19 \pm 0.00$ \\

& GUNet
& $99.32 \pm 0.11$ & $1.23 \pm 0.08$ & $97.91 \pm 0.19$
& $99.65 \pm 0.14$ & $1.99 \pm 0.14$ & $90.83 \pm 0.17$
& $99.61 \pm 0.05$ & $1.54 \pm 0.02$ & $94.41 \pm 0.11$
& $95.28 \pm 0.95$ & $6.14 \pm 0.41$ & $76.63 \pm 0.74$
& $94.96 \pm 0.33$ & $4.28 \pm 0.14$ & $84.32 \pm 0.72$ \\

& DHA
& $99.32 \pm 0.15$ & $1.22 \pm 0.10$ & $97.74 \pm 0.25$
& $99.53 \pm 0.09$ & $2.25 \pm 0.05$ & $89.87 \pm 0.17$
& $99.53 \pm 0.11$ & $1.65 \pm 0.05$ & $93.91 \pm 0.16$
& $94.31 \pm 1.00$ & $6.23 \pm 0.38$ & $76.00 \pm 0.67$
& $94.83 \pm 0.34$ & $5.02 \pm 0.21$ & $82.62 \pm 0.61$ \\

& PalmMamba
& $99.32 \pm 0.11$ & $1.21 \pm 0.06$ & $97.98 \pm 0.18$
& $99.49 \pm 0.10$ & $2.00 \pm 0.09$ & $90.91 \pm 0.09$
& $99.70 \pm 0.13$ & $1.52 \pm 0.07$ & $94.43 \pm 0.11$
& $95.56 \pm 1.27$ & $5.82 \pm 0.34$ & $76.77 \pm 1.44$
& $95.40 \pm 0.46$ & $4.13 \pm 0.08$ & $84.68 \pm 0.74$ \\

& MoCE-IR
& $99.34 \pm 0.13$ & \best{1.15 \pm 0.04} & \second{98.28 \pm 0.08}
& $99.60 \pm 0.10$ & \second{1.82 \pm 0.10} & \second{91.70 \pm 0.18}
& $99.66 \pm 0.14$ & \best{1.45 \pm 0.06} & $94.75 \pm 0.11$
& \second{96.32 \pm 0.52} & \second{5.41 \pm 0.37} & \second{78.17 \pm 0.35}
& \second{95.92 \pm 0.51} & \second{3.85 \pm 0.13} & \second{85.45 \pm 0.60} \\

& BioIR
& $99.34 \pm 0.13$ & $1.19 \pm 0.06$ & $98.11 \pm 0.14$
& $99.63 \pm 0.07$ & $1.96 \pm 0.08$ & $91.16 \pm 0.12$
& \second{99.72 \pm 0.05} & $1.49 \pm 0.04$ & $94.64 \pm 0.15$
& $95.35 \pm 0.61$ & $5.89 \pm 0.35$ & $76.54 \pm 0.68$
& $95.69 \pm 0.25$ & $4.29 \pm 0.14$ & $84.45 \pm 0.58$ \\

& HOGformer
& \second{99.40 \pm 0.12} & \second{1.16 \pm 0.05} & $98.21 \pm 0.07$
& \second{99.67 \pm 0.07} & $1.97 \pm 0.11$ & $91.15 \pm 0.10$
& $99.68 \pm 0.12$ & \second{1.48 \pm 0.04} & \second{94.82 \pm 0.08}
& $95.35 \pm 0.35$ & $5.61 \pm 0.20$ & $77.72 \pm 0.60$
& $95.79 \pm 0.23$ & $4.09 \pm 0.13$ & $85.04 \pm 0.67$ \\

\rowcolor{gray!15}\cellcolor{white}
& \textbf{PalmGIR (Ours)}
& \best{99.43 \pm 0.14} & \second{1.16 \pm 0.03} & \best{98.34 \pm 0.06}
& \best{99.76 \pm 0.14} & \best{1.73 \pm 0.09} & \best{92.16 \pm 0.11}
& \best{99.73 \pm 0.14} & \second{1.48 \pm 0.11} & \best{94.84 \pm 0.17}
& \best{97.29 \pm 0.40} & \best{4.72 \pm 0.32} & \best{79.99 \pm 0.58}
& \best{96.27 \pm 0.28} & \best{3.30 \pm 0.11} & \best{87.27 \pm 0.35} \\

\midrule

\multirow{9}{*}{CO$_3$Net}

& GT
& $99.00 \pm 0.00$ & $1.23 \pm 0.00$ & $97.72 \pm 0.00$
& $100.00 \pm 0.00$ & $1.14 \pm 0.00$ & $96.30 \pm 0.00$
& $100.00 \pm 0.00$ & $1.93 \pm 0.00$ & $95.09 \pm 0.00$
& $100.00 \pm 0.00$ & $2.19 \pm 0.00$ & $90.99 \pm 0.00$
& $97.92 \pm 0.00$ & $2.20 \pm 0.00$ & $91.49 \pm 0.00$ \\

& Blind Degradation
& $95.01 \pm 0.00$ & $3.70 \pm 0.00$ & $89.86 \pm 0.00$
& $75.83 \pm 0.00$ & $14.28 \pm 0.00$ & $60.86 \pm 0.00$
& $97.42 \pm 0.00$ & $4.93 \pm 0.00$ & $75.91 \pm 0.00$
& $74.31 \pm 0.00$ & $12.64 \pm 0.00$ & $52.11 \pm 0.00$
& $75.83 \pm 0.00$ & $12.77 \pm 0.00$ & $60.27 \pm 0.00$ \\

& GUNet
& $98.72 \pm 0.16$ & $1.44 \pm 0.02$ & $96.74 \pm 0.16$
& $99.79 \pm 0.10$ & $2.43 \pm 0.10$ & $88.79 \pm 0.27$
& $99.42 \pm 0.15$ & $2.28 \pm 0.11$ & $93.20 \pm 0.36$
& $96.67 \pm 0.84$ & $5.52 \pm 0.19$ & $80.97 \pm 0.68$
& $95.65 \pm 0.42$ & $4.21 \pm 0.12$ & $82.01 \pm 0.31$ \\

& DHA
& $98.63 \pm 0.07$ & $1.50 \pm 0.07$ & $96.48 \pm 0.10$
& $99.68 \pm 0.16$ & $2.58 \pm 0.09$ & $88.41 \pm 0.30$
& $99.29 \pm 0.16$ & $2.45 \pm 0.07$ & $92.50 \pm 0.27$
& $97.01 \pm 0.52$ & $5.48 \pm 0.21$ & $80.71 \pm 0.82$
& $95.17 \pm 0.50$ & $4.84 \pm 0.16$ & $81.08 \pm 0.38$ \\

& PalmMamba
& $98.69 \pm 0.11$ & $1.45 \pm 0.06$ & $96.83 \pm 0.10$
& $99.83 \pm 0.06$ & $2.42 \pm 0.06$ & $88.84 \pm 0.34$
& $99.42 \pm 0.20$ & $2.28 \pm 0.12$ & $93.20 \pm 0.23$
& $97.64 \pm 0.40$ & $5.07 \pm 0.28$ & $81.53 \pm 0.75$
& $95.46 \pm 0.37$ & $4.22 \pm 0.09$ & $82.36 \pm 0.39$ \\

& MoCE-IR
& \second{98.77 \pm 0.07} & $1.38 \pm 0.05$ & \best{97.06 \pm 0.19}
& \second{99.89 \pm 0.06} & \second{2.09 \pm 0.07} & \second{90.34 \pm 0.23}
& $99.43 \pm 0.16$ & $2.27 \pm 0.11$ & \second{93.35 \pm 0.19}
& \second{97.99 \pm 0.26} & \second{4.61 \pm 0.20} & \second{83.63 \pm 0.75}
& \second{96.15 \pm 0.49} & \second{3.89 \pm 0.07} & \second{83.74 \pm 0.52} \\

& BioIR
& \second{98.77 \pm 0.07} & $1.38 \pm 0.10$ & \second{96.93 \pm 0.11}
& $99.83 \pm 0.09$ & $2.25 \pm 0.08$ & $89.65 \pm 0.20$
& \best{99.46 \pm 0.15} & $2.26 \pm 0.07$ & $93.33 \pm 0.25$
& $97.50 \pm 0.26$ & $4.92 \pm 0.08$ & $82.33 \pm 0.53$
& $96.02 \pm 0.28$ & $4.20 \pm 0.12$ & $82.58 \pm 0.44$ \\

& HOGformer
& \second{98.77 \pm 0.15} & \best{1.36 \pm 0.10} & $96.87 \pm 0.10$
& $99.87 \pm 0.07$ & $2.24 \pm 0.06$ & $89.88 \pm 0.28$
& $99.35 \pm 0.11$ & \best{2.19 \pm 0.07} & $93.31 \pm 0.17$
& $97.85 \pm 0.40$ & $4.73 \pm 0.24$ & $82.92 \pm 0.62$
& $95.92 \pm 0.31$ & $3.97 \pm 0.07$ & $83.39 \pm 0.35$ \\

\rowcolor{gray!15}\cellcolor{white}
& \textbf{PalmGIR (Ours)}
& \best{98.79 \pm 0.07} & \second{1.37 \pm 0.04} & $96.91 \pm 0.10$
& \best{99.90 \pm 0.06} & \best{2.08 \pm 0.03} & \best{90.75 \pm 0.16}
& \best{99.46 \pm 0.11} & \second{2.21 \pm 0.08} & \best{93.40 \pm 0.20}
& \best{98.54 \pm 0.51} & \best{4.09 \pm 0.13} & \best{84.17 \pm 1.06}
& \best{96.40 \pm 0.14} & \best{3.33 \pm 0.09} & \best{85.35 \pm 0.46} \\

\bottomrule
\end{tabular}%
}
\end{table*}

\begin{table*}[h]
\centering
\caption{Rank-1 recognition accuracy(ACC) comparison of different restoration methods on blind degraded palmprint images under the closed-set protocol. Recognition accuracy is reported as mean $\pm$ standard deviation in percentages (\%).}
\label{tab:recognition_accuracy}
\resizebox{0.9\textwidth}{!}{%
\begin{tabular}{l cc cc cc cc cc}
\toprule
\multirow{2}{*}{Method}
& \multicolumn{2}{c}{IITD}
& \multicolumn{2}{c}{TONGJI}
& \multicolumn{2}{c}{PolyU}
& \multicolumn{2}{c}{CASIA}
& \multicolumn{2}{c}{MDMP} \\
\cmidrule(lr){2-3}
\cmidrule(lr){4-5}
\cmidrule(lr){6-7}
\cmidrule(lr){8-9}
\cmidrule(lr){10-11}
& SF2Net & CO$_3$Net
& SF2Net & CO$_3$Net
& SF2Net & CO$_3$Net
& SF2Net & CO$_3$Net
& SF2Net & CO$_3$Net \\
\midrule

GT
& $97.00 \pm 0.00$  & $97.15 \pm 0.00$
& $100.00 \pm 0.00$ & $100.00 \pm 0.00$
& $99.89 \pm 0.00$ & $99.25 \pm 0.00$
& $99.65 \pm 0.00$ & $99.31 \pm 0.00$
& $98.96 \pm 0.00$ & $99.17 \pm 0.00$ \\
\midrule

Blind Degradation
& $88.87 \pm 0.00$ & $94.44 \pm 0.00$
& $73.47 \pm 0.00$ & $82.85 \pm 0.00$
& $92.90 \pm 0.00$ & $91.08 \pm 0.00$
& $75.69 \pm 0.00$ & $87.85 \pm 0.00$
& $82.50 \pm 0.00$ & $91.98 \pm 0.00$ \\

GUNet
& $96.43 \pm 0.24$ & $96.58 \pm 0.20$
& $99.10 \pm 0.12$ & $99.90 \pm 0.03$
& $98.21 \pm 0.05$ & $97.88 \pm 0.10$
& $95.69 \pm 0.95$ & $97.15 \pm 1.17$
& $97.52 \pm 0.20$ & $97.98 \pm 0.21$ \\

DHA
& $96.49 \pm 0.34$ & $96.58 \pm 0.24$
& $98.92 \pm 0.18$ & $99.91 \pm 0.03$
& $98.19 \pm 0.04$ & $97.87 \pm 0.20$
& $94.72 \pm 0.71$ & $97.22 \pm 0.66$
& $97.12 \pm 0.31$ & $97.98 \pm 0.36$ \\

PalmMamba
& $96.43 \pm 0.27$ & $96.61 \pm 0.21$
& $99.03 \pm 0.26$ & $99.90 \pm 0.07$
& $98.21 \pm 0.09$ & $98.00 \pm 0.19$
& $95.59 \pm 0.73$ & $96.67 \pm 0.52$
& $97.44 \pm 0.33$ & $98.02 \pm 0.13$ \\

MoCE-IR
& $\uline{96.80 \pm 0.11}$ & $\uline{96.63 \pm 0.28}$
& $\uline{99.36 \pm 0.19}$ & $\uline{99.92 \pm 0.05}$
& $\uline{98.36 \pm 0.08}$ & $97.98 \pm 0.16$
& $96.46 \pm 0.92$ & $97.15 \pm 0.77$
& $\uline{97.77 \pm 0.11}$ & $\uline{98.27 \pm 0.19}$ \\

BioIR
& $96.63 \pm 0.28$ & $\uline{96.63 \pm 0.29}$
& $99.22 \pm 0.13$ & $\uline{99.92 \pm 0.05}$
& $98.35 \pm 0.08$ & $97.93 \pm 0.08$
& $95.69 \pm 0.81$ & $97.22 \pm 0.98$
& $97.52 \pm 0.15$ & $98.04 \pm 0.27$ \\

HOGformer
& $96.66 \pm 0.21$ & $96.61 \pm 0.21$
& $99.19 \pm 0.08$ & $\mathbf{99.93 \pm 0.04}$
& $98.34 \pm 0.05$ & $\mathbf{98.04 \pm 0.13}$
& $\uline{96.53 \pm 0.69}$ & $\uline{97.50 \pm 0.74}$
& $97.56 \pm 0.20$ & $98.12 \pm 0.13$ \\

\rowcolor{gray!15}
\textbf{PalmGIR (Ours)}
& $\mathbf{96.86 \pm 0.10}$ & $\mathbf{96.72 \pm 0.20}$
& $\mathbf{99.44 \pm 0.13}$ & $\uline{99.92 \pm 0.05}$
& $\mathbf{98.39 \pm 0.09}$ & $\uline{98.03 \pm 0.15}$
& $\mathbf{96.61 \pm 0.79}$ & $\mathbf{97.83 \pm 0.51}$ 
& $\mathbf{97.81 \pm 0.13}$ & $\mathbf{98.42 \pm 0.23}$ \\

\bottomrule
\end{tabular}%
}
\end{table*}

To evaluate whether the restored palmprints preserve identity-discriminative information, we further conduct downstream palmprint recognition experiments using two recent palmprint recognition networks, SF2Net~\cite{liu2025sf2net} and CO$_3$Net~\cite{yang2023co}. The evaluation is performed on IITD, TONGJI, PolyU, CASIA, and MDMP. For IITD, the right-hand subset is used for recognition evaluation, while for the other datasets, the corresponding palm-identity-disjoint test sets are adopted. For each dataset, the evaluation samples are divided into gallery and probe subsets at a ratio of $2:3$, with images from each test palm identity distributed between the two subsets. In all recognition experiments, the recognition networks are trained only on clean palmprint images and are kept fixed when evaluating the restored images produced by different restoration methods.

We evaluate the restoration methods under both unseen-identity and closed-set protocols. In the unseen-identity protocol, each recognition network is trained once on the corresponding clean training set of each dataset and then frozen during evaluation. Since the training and testing palm identities are mutually exclusive, all identities in the gallery and probe subsets are unseen during recognizer training. The gallery and probe embeddings extracted by SF2Net and CO$_3$Net are matched using cosine similarity. To evaluate both identification and verification performance, we report Rank-1 identification accuracy, equal error rate (EER), and TAR at FAR=$10^{-3}$.
In the closed-set protocol, each recognition network is trained once using the clean gallery subset and then kept fixed when evaluating the corresponding restored probe images, where the gallery and probe share the same set of palm identities. Following the conventional identification setting, Rank-1 recognition accuracy is reported for this protocol.

These two complementary protocols evaluate identity preservation from different perspectives. The unseen-identity protocol provides a stricter evaluation of whether the restored palmprints preserve discriminative identity information for palm identities that are not involved in recognizer training, whereas the closed-set protocol measures recognition performance for palm identities observed during recognizer training.
The recognition results are reported in Tables~\ref{tab:open_set_recognition} and~\ref{tab:recognition_accuracy}. Under both recognition protocols and the two recognizers, PalmGIR achieves competitive recognition performance. These results indicate that PalmGIR can effectively mitigate complex degradations while preserving identity-discriminative information in palmprint images, thereby supporting downstream biometric recognition.

\begin{table}[t]
\centering
\caption{Ablation studies of individual components and the Energy Neutralization Strategy (ENS) in PalmGIR. ACC (\%) denotes the Rank-1 recognition accuracy evaluated by CO$_3$Net under the closed-set protocol.}
\label{tab:ablation}
\resizebox{0.9\columnwidth}{!}{%
\begin{tabular}{l ccc ccc}
\toprule
\rowcolor{gray!15} \multicolumn{7}{c}{\textbf{Ablation Studies of Individual Components}} \\ \midrule
Model Variant & L-PCNEM & GDGM & RRB & PSNR$\uparrow$ & SSIM$\uparrow$ & ACC$\uparrow$ \\ \midrule
Base              & \ding{55} & \ding{55} & \ding{55} & 26.69      & 0.7557      & 97.81      \\
Variant 1         & \ding{51} & \ding{55} & \ding{55} & 27.05      & 0.7576      & 98.02     \\
Variant 2         & \ding{55} & \ding{51} & \ding{55} & 27.19      & 0.7624      & 98.23      \\
Variant 3         & \ding{51} & \ding{51} & \ding{55} & 27.27      & 0.7653      & 98.30      \\
\textbf{PalmGIR}  & \ding{51} & \ding{51} & \ding{51} & \textbf{27.45}   & \textbf{0.7697}   &  \textbf{98.42}  \\ \midrule

\rowcolor{gray!15} \multicolumn{7}{c}{\textbf{Ablation Studies of Energy Neutralization Strategy}} \\ \midrule
Model Variant& \multicolumn{3}{c}{Description} & PSNR$\uparrow$ & SSIM$\uparrow$ & ACC$\uparrow$ \\ \midrule
Variant 4   & \multicolumn{3}{c}{Variant 1 w/o ENS}  & 26.94     & 0.7567      & 97.92     \\
Variant 5   & \multicolumn{3}{c}{Variant 3 w/o ENS}  & 27.22     & 0.7638      & 98.06      \\
Variant 6   & \multicolumn{3}{c}{PalmGIR w/o ENS}    & 27.31     & 0.7677      & 98.26      \\ 
Variant 7   & \multicolumn{3}{c}{PalmGIR w/ PCEM}    & 27.36     & 0.7685      & 98.33      \\ 
\bottomrule
\end{tabular}%
}
\end{table}
\subsection{Ablation Studies}
To systematically investigate the contribution of each core component in the PalmGIR framework, we conduct ablation studies on the MDMP dataset, with the quantitative results summarized in Table~\ref{tab:ablation}. For each model variant, performance is evaluated from two perspectives: visual reconstruction quality and identity discrimination capability. The latter is assessed by computing the Rank-1 palmprint recognition accuracy of the restored images under the closed-set protocol using CO$_3$Net. Variants 1, 2, and 3 exclude the RRB and generate the final outputs through a standard $3 \times 3$ convolution. Experimental results show that these variants achieve consistent improvements across the relevant evaluation metrics, supporting the effectiveness of incorporating deep palm crease energy priors and bidirectional dynamic feature guidance into the network. Furthermore, the complete PalmGIR model equipped with the RRB achieves the best overall performance among the evaluated variants, demonstrating the effectiveness of introducing explicit supervision and residual feature modulation within a high-dimensional feature space for improving both reconstruction quality and identity discrimination capability.

In addition, we further investigate the specific impact of the ENS. By disabling ENS in Model Variants 1, 3, and the complete PalmGIR framework, we construct Variants 4 to 7 for comparative analysis. Specifically, Variants 4 and 5 disable ENS within the L-PCNEM module, causing it to degenerate into L-PCEM. Variant 6 builds upon L-PCEM and introduces supervision using pseudo palm crease energy labels extracted by PCEM, while Variant 7 applies L-PCNEM in the network architecture but adopts PCEM for supervision. Experimental results show that the variants with ENS disabled generally exhibit lower visual reconstruction quality and identity discrimination capability than their corresponding counterparts with ENS enabled. These results support the effectiveness of ENS in improving the overall performance of PalmGIR.

\begin{figure}[t]
    \centering
    \includegraphics[width=0.75\columnwidth]{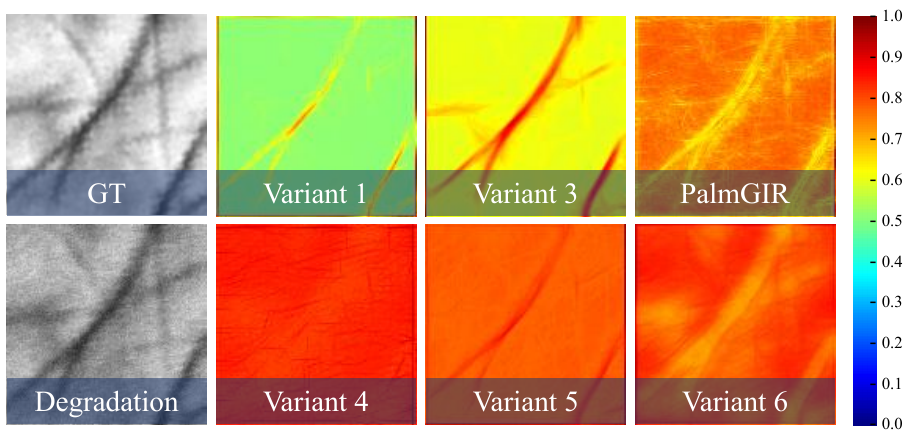} 
    \caption{Visual comparison of deep palm crease energy maps produced by the L-PCNEM/L-PCEM modules of different model variants.}
    \label{fig:ens_visualization} 
\end{figure}

To further illustrate the effect of ENS, we visualize the deep palm crease energy maps produced by the L-PCNEM/L-PCEM modules of different variants within the last PalmGBlock of the first encoder stage. Specifically, a max-response operation is applied along the channel dimension to visualize the energy distribution. As shown in Fig.~\ref{fig:ens_visualization}, compared with Variants 4, 5, and 6, Variants 1, 3, and PalmGIR produce more distinct palm-crease-related responses, demonstrating the effectiveness of ENS in enhancing deep palm crease energy representation.

\subsection{Explorations}
\begin{table}[b]
\centering
\caption{Comparison of different feature interaction mechanisms under different attention configurations.}
\label{tab:attention_comparison}
\setlength{\tabcolsep}{3.5pt}
\renewcommand{\arraystretch}{0.90}
\resizebox{0.9\columnwidth}{!}{%
\begin{tabular}{l cc cc cc}
\toprule
\multirow{2}{*}{Interaction}
& \multicolumn{2}{c}{Configuration}
& \multicolumn{2}{c}{Complexity}
& \multicolumn{2}{c}{Performance} \\
\cmidrule(lr){2-3}
\cmidrule(lr){4-5}
\cmidrule(lr){6-7}
& Window & Heads
& Params (M)$\downarrow$ & GFLOPs$\downarrow$
& PSNR$\uparrow$ & SSIM$\uparrow$ \\
\midrule

\multirow{3}{*}{CA-Pix}
& 4 & 4 & 8.61 & 19.30 & 27.19 & 0.7656 \\
& 8 & 4 & 8.61 & 20.20 & 27.22 & 0.7651 \\
& 8 & 8 & 8.61 & 20.20 & 27.20 & 0.7651 \\
\midrule

\multirow{3}{*}{CA-Palm}
& 4 & 4 & 8.61 & 19.30 & 27.09 & 0.7674 \\
& 8 & 4 & 8.61 & 20.20 & 27.18 & 0.7693 \\
& 8 & 8 & 8.61 & 20.20 & 27.27 & 0.7693 \\
\midrule

\multirow{3}{*}{Bi-CA}
& 4 & 4 & 10.66 & 23.22 & 27.18 & 0.7677 \\
& 8 & 4 & 10.66 & 25.04 & 27.31 & 0.7692 \\
& 8 & 8 & 10.66 & 25.04 & 27.34 & 0.7695 \\
\midrule

\rowcolor{gray!15}
\textbf{GDGM}
& -- & --
& \textbf{8.19} & \textbf{19.13}
& \textbf{27.45} & \textbf{0.7697} \\

\bottomrule
\end{tabular}%
}
\end{table}

\textbf{1) Efficiency Analysis of GDGM.}
To verify the efficiency of the proposed GDGM in feature fusion, we replace the GDGM in PalmGIR with Cross-Attention and Bi-Cross-Attention mechanisms, respectively, and conduct comparative experiments. In the Cross-Attention setting, the pixel feature stream $F_{pix}$ and the palm crease feature stream $F_{palm}$ are alternatively used as the Query, while the other feature stream serves as the Key and Value, resulting in two interaction configurations denoted as CA-Pix and CA-Palm, respectively. In contrast, the Bi-Cross-Attention mechanism consists of two symmetric Cross-Attention modules to enable bidirectional feature interaction and is denoted as Bi-CA. Both attention mechanisms are implemented based on the standard self-attention framework \cite{vaswani2017attention, dosovitskiy2020image}. We evaluate three different combinations of window size and number of attention heads, with the corresponding results reported in Table~\ref{tab:attention_comparison}. Experimental results show that, compared with Cross-Attention and Bi-Cross-Attention under different configurations, the proposed GDGM achieves better overall performance while requiring fewer parameters and lower computational cost. These results indicate that GDGM enables more efficient cross-feature interaction and fusion.

\begin{table}[t]
\centering
\caption{Ablation studies on the RRB. We investigate the specific contributions of the prediction branch and the refinement branch within the RRB, as well as the explicit supervision from the palm crease loss ($\mathcal{L}_{palm}$).}
\label{tab:rrb_ablation}
\resizebox{0.9\columnwidth}{!}{%
\begin{tabular}{l ccc cc}
\toprule
\multirow{2}{*}{Model Variant} & \multicolumn{2}{c}{RRB} & \multirow{2}{*}{$\mathcal{L}_{palm}$} & \multirow{2}{*}{PSNR$\uparrow$} & \multirow{2}{*}{SSIM$\uparrow$} \\
\cmidrule(lr){2-3}
& Prediction & Refinement & & & \\ \midrule
Variant A & \ding{55} & \ding{55} & \ding{55} & 27.27 & 0.7653 \\
Variant B & \ding{55} & \ding{51} & \ding{55} & 27.34 & 0.7670 \\
Variant C & \ding{55} & \ding{55} & \ding{51} & 27.31 & 0.7662 \\
Variant D & \ding{55} & \ding{51} & \ding{51} & 27.38 & 0.7676 \\
\rowcolor{gray!15} \textbf{PalmGIR} & \ding{51} & \ding{51} & \ding{51} & \textbf{27.45} & \textbf{0.7697} \\ \bottomrule
\end{tabular}%
}
\end{table}

\textbf{2) Effectiveness Analysis of RRB.}
To investigate the effectiveness of the RRB, we conduct an ablation study on its prediction branch, refinement branch, and the explicit supervision provided by $\mathcal{L}_{palm}$. Based on the baseline architecture equipped with L-PCNEM and GDGM, we construct Variants A--D, as reported in Table~\ref{tab:rrb_ablation}. It should be noted that PCNEM is fully differentiable. Therefore, when the prediction branch is removed while $\mathcal{L}_{palm}$ is retained, as in Variants C and D, PCNEM is directly applied to the restored image to extract its palm crease response, and $\mathcal{L}_{palm}$ is computed using the $L_1$ distance between this response and the corresponding pseudo palm crease energy target.
The results show that introducing the refinement branch or $\mathcal{L}_{palm}$ individually provides consistent improvements over the baseline. Combining the refinement branch with explicit palm crease supervision further improves the restoration performance. The complete PalmGIR, which additionally incorporates the prediction branch to provide an explicit palm-crease-related response for feature modulation, achieves the best performance among the evaluated variants. These results indicate that the prediction branch, refinement branch, and palm crease supervision are complementary, and their joint use contributes to improved reconstruction quality and preservation of palm-crease-related structures.

\begin{table*}[b]
\centering
\caption{Quantitative evaluation of palm crease structural-response consistency. NRMSE measures the normalized difference between continuous PCNEM response maps, while Dice measures the overlap between binarized high-response regions using the Top 10\% responses.}
\label{tab:energy_fidelity}
\resizebox{0.8\textwidth}{!}{%
\begin{tabular}{l cc cc cc cc cc}
\toprule
\multirow{2}{*}{Method}
& \multicolumn{2}{c}{IITD}
& \multicolumn{2}{c}{TONGJI}
& \multicolumn{2}{c}{PolyU}
& \multicolumn{2}{c}{CASIA}
& \multicolumn{2}{c}{MDMP} \\

\cmidrule(lr){2-3}
\cmidrule(lr){4-5}
\cmidrule(lr){6-7}
\cmidrule(lr){8-9}
\cmidrule(lr){10-11}

& NRMSE$\downarrow$ & Dice$\uparrow$
& NRMSE$\downarrow$ & Dice$\uparrow$
& NRMSE$\downarrow$ & Dice$\uparrow$
& NRMSE$\downarrow$ & Dice$\uparrow$
& NRMSE$\downarrow$ & Dice$\uparrow$ \\

\midrule

Blind Degradation
& 0.1209 & 0.4977
& 0.2000 & 0.1551
& 0.1300 & 0.3684
& 0.2197 & 0.1393
& 0.1672 & 0.2873 \\

GUNet
& 0.0694 & 0.6952
& 0.1232 & 0.4032
& 0.0949 & 0.5377
& 0.1080 & 0.3880
& 0.1009 & 0.4879 \\

DHA
& 0.0712 & 0.6842
& 0.1123 & 0.4196
& 0.0946 & 0.5305
& 0.1043 & 0.4009
& 0.0987 & 0.4873 \\

PalmMamba
& 0.0687 & 0.6996
& 0.1220 & 0.4064
& 0.0940 & 0.5473
& 0.1064 & 0.4050
& 0.1003 & 0.4983 \\

MoCE-IR
& \uline{0.0658} & 0.7241
& \uline{0.1059} & \uline{0.4762}
& \textbf{0.0911} & \uline{0.5659}
& \uline{0.0997} & \uline{0.4607}
& \uline{0.0917} & \uline{0.5426} \\

BioIR
& \uline{0.0658} & 0.7241
& 0.1072 & 0.4551
& 0.0919 & 0.5609
& 0.1009 & 0.4286
& 0.0933 & 0.5238 \\

HOGformer
& 0.0667 & \uline{0.7246}
& 0.1065 & 0.4591
& 0.0917 & 0.5618
& 0.0999 & 0.4446
& 0.0919 & 0.5355 \\

\rowcolor{gray!15}
\textbf{PalmGIR (Ours)}
& \textbf{0.0633} & \textbf{0.7396}
& \textbf{0.1058} & \textbf{0.4965}
& \textbf{0.0911} & \textbf{0.5673}
& \textbf{0.0994} & \textbf{0.4942}
& \textbf{0.0900} & \textbf{0.5731} \\

\bottomrule
\end{tabular}%
}
\end{table*}

\begin{table}[t]
\centering
\caption{Sensitivity analysis of Dice under different high-response thresholds on MDMP.}
\label{tab:threshold_sensitivity}
\resizebox{0.8\columnwidth}{!}{%
\begin{tabular}{lcccc}
\toprule
Method & Top 5\% & Top 10\% & Top 15\% & Top 20\% \\
\midrule
Blind Degradation & 0.2643 & 0.2873 & 0.3123 & 0.3424 \\
GUNet             & 0.4776 & 0.4879 & 0.4917 & 0.5030 \\
DHA               & 0.4832 & 0.4873 & 0.4898 & 0.5011 \\
PalmMamba         & 0.4928 & 0.4983 & 0.4992 & 0.5086 \\
MoCE-IR           & \uline{0.5587} & \uline{0.5426} & \uline{0.5318} & \uline{0.5350} \\
BioIR             & 0.5328 & 0.5238 & 0.5189 & 0.5253 \\
HOGformer         & 0.5502 & 0.5355 & 0.5268 & 0.5312 \\
\rowcolor{gray!15}
\textbf{PalmGIR (Ours)} & \textbf{0.5971} & \textbf{0.5731} & \textbf{0.5565} & \textbf{0.5555} \\
\bottomrule
\end{tabular}
}
\end{table}

\textbf{3) Consistency Analysis of Palm Crease Structural Responses.}
Consistent palm crease structures are important for robust palmprint recognition. However, pixel-wise metrics such as PSNR and SSIM may be insufficient to reflect subtle structural variations in palm crease regions. Therefore, we further introduce an auxiliary palm crease structural-response consistency evaluation. Specifically, the clean high-quality image is used as the reference image, and the same PCNEM extractor is applied to both the clean reference image and the restored image to obtain their corresponding palm crease energy response maps. The response map extracted from the clean image is used as the reference response.

Given the reference response map $E_{ref}$ and the response map $E_{pred}$ extracted from the restored image, the Normalized Root Mean Square Error (NRMSE) is defined as
\begin{equation}
\mathrm{NRMSE}
=
\frac{
\sqrt{
\frac{1}{N}
\sum_{i=1}^{N}
\left(
E_{ref}^{i}-E_{pred}^{i}
\right)^2
}
}{
\max(E_{ref})-\min(E_{ref})
}.
\end{equation}
where $N$ denotes the number of elements in the response map. A lower NRMSE indicates a smaller difference between the two continuous energy distributions.

We also compute the Dice score between binarized high-response regions. Specifically, the responses with the highest energy values are retained to form binary masks, and the Top 10\% setting is adopted in Table~\ref{tab:energy_fidelity} as a representative reference threshold. Since the choice of threshold may affect the Dice value, we additionally evaluate Top 5\%, 10\%, 15\%, and 20\% settings on MDMP, as reported in Table~\ref{tab:threshold_sensitivity}. The overall comparison remains consistent across these thresholds.

As shown in Table~\ref{tab:energy_fidelity}, PalmGIR achieves favorable NRMSE and Dice results across the evaluated datasets, indicating better consistency between the palm-crease-related responses of the restored and clean images. It should be noted that the palm crease responses extracted by PCNEM may not perfectly represent the actual palm crease structures. Therefore, this analysis is used only as an auxiliary diagnostic of structural-response consistency to provide a reference for palm crease structural similarity, rather than as an independent measure of palm crease extraction accuracy, true line topology, connectivity, or fragmentation.

\textbf{4) Robustness Analysis under Distribution Shifts.}
Robust palmprint restoration should maintain stable performance when the degradation patterns or acquisition domains encountered during testing differ from those used during training. However, the original evaluation mainly considers synthetic degradations drawn from the same degradation families and dataset domains used during training, which is insufficient to characterize robustness under distribution shifts. To provide a more stringent evaluation, we introduce two additional protocols, namely degradation distribution-shift evaluation and cross-dataset evaluation, and apply them consistently to all compared restoration methods.

First, for degradation distribution shift, we keep the model training process unchanged and design two types of degradation patterns that were not seen during training, which are used only at test time to replace the corresponding original degradation forms. For low-light degradation, the uniform linear brightness attenuation used during training is replaced at test time by a spatially varying nonlinear illumination model. For local information loss, the rectangular masks used during training are replaced at test time by connected irregular polygon masks. Based on these two unseen degradation patterns, we further construct three degradation distribution-shift evaluation settings. The unseen nonlinear low-light model is first evaluated as a single-degradation test to independently examine the restoration capability of the model under unseen illumination distributions, denoted as Unseen Low-light. Similarly, the unseen irregular polygon mask is evaluated as a single-degradation test to examine robustness to unseen occlusion shapes, denoted as Irregular Mask. We further introduce both unseen degradation forms into the original compound blind degradation process to construct an Out-of-Distribution Blind Degradation (OOD Blind) setting, thereby evaluating robustness when multiple unseen degradation patterns occur jointly.

For Unseen Low-light, the uniform linear attenuation used during training is replaced only at test time by a spatially varying nonlinear low-light model, $\mathcal{A}_{\mathrm{ood}}(I)=L(x,y)\odot I^{\gamma}+N_l$, where $L(x,y)=\alpha_{\min}+(\alpha_{\max}-\alpha_{\min})\exp\left(-\frac{(x-c_x)^2+(y-c_y)^2}{2s^2}\right)$ defines a smooth spatial illumination field. Specifically, $\alpha_{\min}\in[0.60,0.75]$ and $\alpha_{\max}\in[0.80,1.00]$ determine the illumination range, $\gamma\in[1.2,2.0]$ controls the nonlinear darkening strength, and the illumination center $(c_x,c_y)$ is randomly sampled from $[0.2,0.8]\times[0.2,0.8]$ in normalized image coordinates. The spatial extent is controlled by $s\in[0.50,0.70]$, while $N_l\sim\mathcal{N}(0,0.01^2)$ introduces a weak Gaussian perturbation.

For Irregular Mask, the rectangular mask used during training is similarly replaced only at test time with a single connected irregular polygon, while the target missing-area ratio is set to $r_m\in[0.05,0.1]$. The polygon contains $N_v\in\{8,\ldots,14\}$ ordered boundary vertices, with radial perturbation $\rho_i\sim\mathcal{U}(0.65,1.35)$, aspect-ratio parameter $a\sim\mathcal{U}(0.65,1.35)$, and angular perturbation $\Delta\theta_i\sim\mathcal{U}\left(-0.18\frac{2\pi}{N_v},0.18\frac{2\pi}{N_v}\right)$. It is then uniformly scaled according to $s_m=\sqrt{r_mHW/A_u}$, where $A_u$ denotes the initial polygon area, and is randomly placed within the image.

For OOD Blind, both the unseen nonlinear low-light degradation and irregular occlusion are introduced into the original compound blind degradation process. Except that the low-light and local information-loss components are replaced by these unseen degradation forms, all other degradation types, parameter settings, and composition strategies remain consistent with those used in the original blind degradation experiments. All trained models are directly evaluated under the three distribution-shift settings without any further training or adaptation, thereby directly assessing their robustness to unseen degradation distributions.

Second, for cross-dataset evaluation, we modify the original MDMP construction to introduce an explicit acquisition-domain shift between training and testing. Specifically, only the samples from IITD, TONGJI, and PolyU within MDMP are used to construct the training set, while all CASIA samples in MDMP are completely excluded from model training and used exclusively as an unseen acquisition domain for testing. Except for the change in the training and testing domains, the degradation parameters, blind degradation process, and other experimental configurations of all methods are kept consistent with those used in the main experiments.

These experiments focus on robustness under synthetic degradation shifts and unseen acquisition domains rather than full real-world generalization.

As shown in Table~\ref{tab:distribution_shift}, PalmGIR achieves competitive performance across all distribution-shift settings, supporting its robustness under degradation-pattern shifts and unseen acquisition domains.

\begin{table*}[t]
\centering
\caption{Restoration performance of different methods under degradation-distribution and cross-dataset shifts. The unseen low-light and irregular-mask settings evaluate restoration under single degradation shifts, while OOD Blind combines the unseen degradation patterns in the blind restoration setting. Cross-Dataset Blind denotes training on IITD, TONGJI, and PolyU and testing exclusively on CASIA using the original blind degradation process.}
\label{tab:distribution_shift}
\resizebox{0.7\textwidth}{!}{%
\begin{tabular}{l cc cc cc cc}
\toprule
\multirow{2}{*}{Method}
& \multicolumn{2}{c}{Unseen Low-light}
& \multicolumn{2}{c}{Irregular Mask}
& \multicolumn{2}{c}{OOD Blind}
& \multicolumn{2}{c}{Cross-Dataset Blind} \\
\cmidrule(lr){2-3}
\cmidrule(lr){4-5}
\cmidrule(lr){6-7}
\cmidrule(lr){8-9}
& PSNR$\uparrow$ & SSIM$\uparrow$
& PSNR$\uparrow$ & SSIM$\uparrow$
& PSNR$\uparrow$ & SSIM$\uparrow$
& PSNR$\uparrow$ & SSIM$\uparrow$ \\

\midrule

GUNet
& 19.80 & 0.9056
& 37.65 & 0.9618
& 20.45 & 0.7348
& 27.23 & 0.8832 \\

DHA
& 19.76 & 0.9026
& 36.84 & 0.9585
& 20.47 & 0.7369
& 27.19 & 0.8831 \\

PalmMamba
& 19.58 & 0.9039
& 37.67 & 0.9619
& 20.45 & 0.7384
& 27.43 & 0.8824 \\

MoCE-IR
& 20.73 & \uline{0.9171}
& \uline{38.25} & \uline{0.9639}
& 20.77 & \uline{0.7531}
& \uline{27.69} & 0.8939 \\

BioIR
& 20.87 & 0.9052
& 37.72 & 0.9622
& \textbf{21.08} & 0.7451
& 27.66 & 0.8927 \\

HOGformer
& \uline{20.92} & 0.9138
& 38.02 & 0.9634
& 20.83 & 0.7529
& 27.51 & \uline{0.8952} \\

\rowcolor{gray!15}
\textbf{PalmGIR (Ours)}
& \textbf{20.95} & \textbf{0.9175}
& \textbf{38.88} & \textbf{0.9670}
& \uline{21.02} & \textbf{0.7623}
& \textbf{27.93} & \textbf{0.8962} \\

\bottomrule
\end{tabular}%
}
\end{table*}

\section{Discussion}

\textbf{Knowledge Gap.}
As a highly distinctive biometric trait, palmprints have important applications in identity authentication and security systems. However, under non-ideal contactless acquisition conditions, palmprint images are often affected by complex degradations, such as Gaussian noise, motion blur, low illumination, and physical occlusion. Although existing general-purpose and palmprint-specific restoration models have made substantial progress, they often do not explicitly model and utilize palm-specific topological structures, particularly identity-discriminative principal lines and wrinkles. Consequently, these structural cues may not be sufficiently preserved during restoration, which can affect both visual reconstruction quality and downstream biometric recognition.

\textbf{Proposed Method.}
To address this limitation, we propose PalmGIR, a palm crease energy-guided identity-preserving restoration network. Its core idea is to explicitly model and inject palm-specific crease energy priors to guide the restoration process toward identity-discriminative structural information. To this end, we first design a Palm Crease Neutralized Energy Module (PCNEM), in which an Energy Neutralization Strategy (ENS) is introduced to enhance the distinction between prominent directional responses and non-target background responses in palm crease energy representation. Building upon this foundation, PalmGIR further incorporates three key components: 1) a learnable deep Palm Crease Neutralized Energy Module (L-PCNEM), which adaptively models palm crease energy distributions in the deep feature space; 2) a Global Dynamic Guidance Module (GDGM), which enables bidirectional guidance and efficient fusion between the pixel and palm crease feature streams through dynamic convolution; and 3) a Residual Refinement Block (RRB), which performs residual feature modulation and refinement under explicit palm crease energy supervision. Experimental results demonstrate competitive restoration performance, improved downstream palmprint recognition, and favorable palm crease structural-response consistency, supporting the effectiveness of the proposed design.

\begin{figure}[t]
    \centering
    \includegraphics[width=0.8\columnwidth]{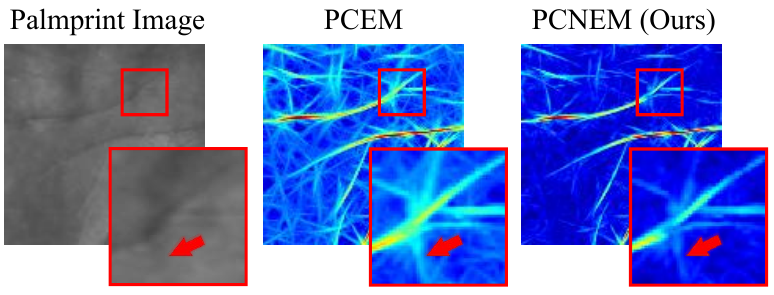}
    \caption{Example of an erroneous palm-crease-related response produced by PCNEM. The arrow indicates a palm shadow rather than a true palm crease.}
    \label{fig:pcnem_wrong}
\end{figure}

\textbf{Limitations.}
Although PalmGIR achieves promising performance, its effectiveness is still influenced by the reliability of the palm crease energy priors. The ablation results indicate that the quality of palm crease energy representation has an important impact on the overall restoration performance. Although PCNEM can more effectively suppress non-target background responses while preserving prominent palm-crease-related responses, it may still produce erroneous responses under severe background interference or when palm crease information is substantially weakened, as illustrated in Fig.~\ref{fig:pcnem_wrong}. This limitation mainly arises from two aspects: 1) the limited representation capability of the Gaussian-MFRAT kernel; and 2) the limitations of the maximum-response mechanism and ENS under extreme interference. Although the RRB provides a certain degree of tolerance to such prior errors through feature modulation and refinement, it cannot completely eliminate the bias introduced during palm crease energy extraction. Therefore, future work will explore feature extraction kernels better tailored to palm-specific topological structures and more robust paradigms for palm crease energy modeling.

In addition, the current evaluation is mainly based on pre-extracted and normalized palmprint ROIs. More challenging outdoor and handheld mobile scenarios involving stronger illumination variation, motion, pose changes, and sensor differences remain to be investigated. Future work will further explore joint ROI localization and restoration under such conditions.

\section{Conclusion}
This paper proposes PalmGIR, a palm crease energy-guided identity-preserving restoration framework for blind degraded palmprint images. PalmGIR explicitly incorporates palm-specific crease priors into the restoration process to improve image reconstruction while preserving identity-discriminative information. Specifically, we design a Palm Crease Neutralized Energy Module (PCNEM) with an Energy Neutralization Strategy (ENS) to enhance the distinction between prominent directional responses and non-target background responses. Building upon PCNEM, we further develop a learnable PCNEM (L-PCNEM), a Global Dynamic Guidance Module (GDGM), and a Residual Refinement Block (RRB) to model deep palm crease energy, enable bidirectional cross-feature interaction, and perform residual feature refinement under explicit palm crease supervision, respectively. Extensive experiments demonstrate that PalmGIR achieves competitive restoration performance, improves downstream palmprint recognition, and maintains favorable robustness under degradation-pattern shifts and unseen acquisition domains. These results support the effectiveness of incorporating palm-specific structural priors into identity-preserving palmprint restoration.

\bibliographystyle{IEEEtran}
\bibliography{refs}

\end{document}